\documentclass{article}
\usepackage[T1]{fontenc}
\PassOptionsToPackage{nonamebreak}{natbib}
\usepackage{iclr2027_conference,times}

\usepackage{graphicx}
\usepackage{wrapfig}
\usepackage{float}
\usepackage{booktabs}
\usepackage{multirow}
\usepackage{xcolor}
\usepackage[ruled,linesnumbered]{algorithm2e}
\usepackage{amsmath,amssymb}
\usepackage{hyperref}
\usepackage{url}
\hypersetup{
  pdftitle={ViSPaC: Visual Spatial Pose Codec for Camera-Controlled Video Generation},
  pdfauthor={Jiawei Zhang, Yu Liu, Luyang Tang, Jiaqi Chen, Yongchang Zhang, Mingchao Sun, Hongyu Pan, Mu Xu},
  hidelinks,
  bookmarksnumbered=true
}


\newcommand{\ours}{\textbf{ViSPaC (ours)}}
\title{ViSPaC: Visual Spatial Pose Codec \\ for Camera-Controlled Video Generation}

\author{%
  \makebox[\dimexpr\textwidth-2\tabcolsep\relax][c]{\bfseries Jiawei Zhang\quad Yu Liu\quad Luyang Tang\quad Jiaqi Chen}\\
  \makebox[\dimexpr\textwidth-2\tabcolsep\relax][c]{\bfseries Yongchang Zhang\quad Mingchao Sun\quad Hongyu Pan\quad Mu Xu}\\[4pt]
  \makebox[\dimexpr\textwidth-2\tabcolsep\relax][c]{Amap, Alibaba Group}}

\iclrfinalcopy
\begin{document}

\begin{figure}[!t]
  \maketitle
  \vspace{-10pt}
  \centering
  \includegraphics[width=\linewidth]{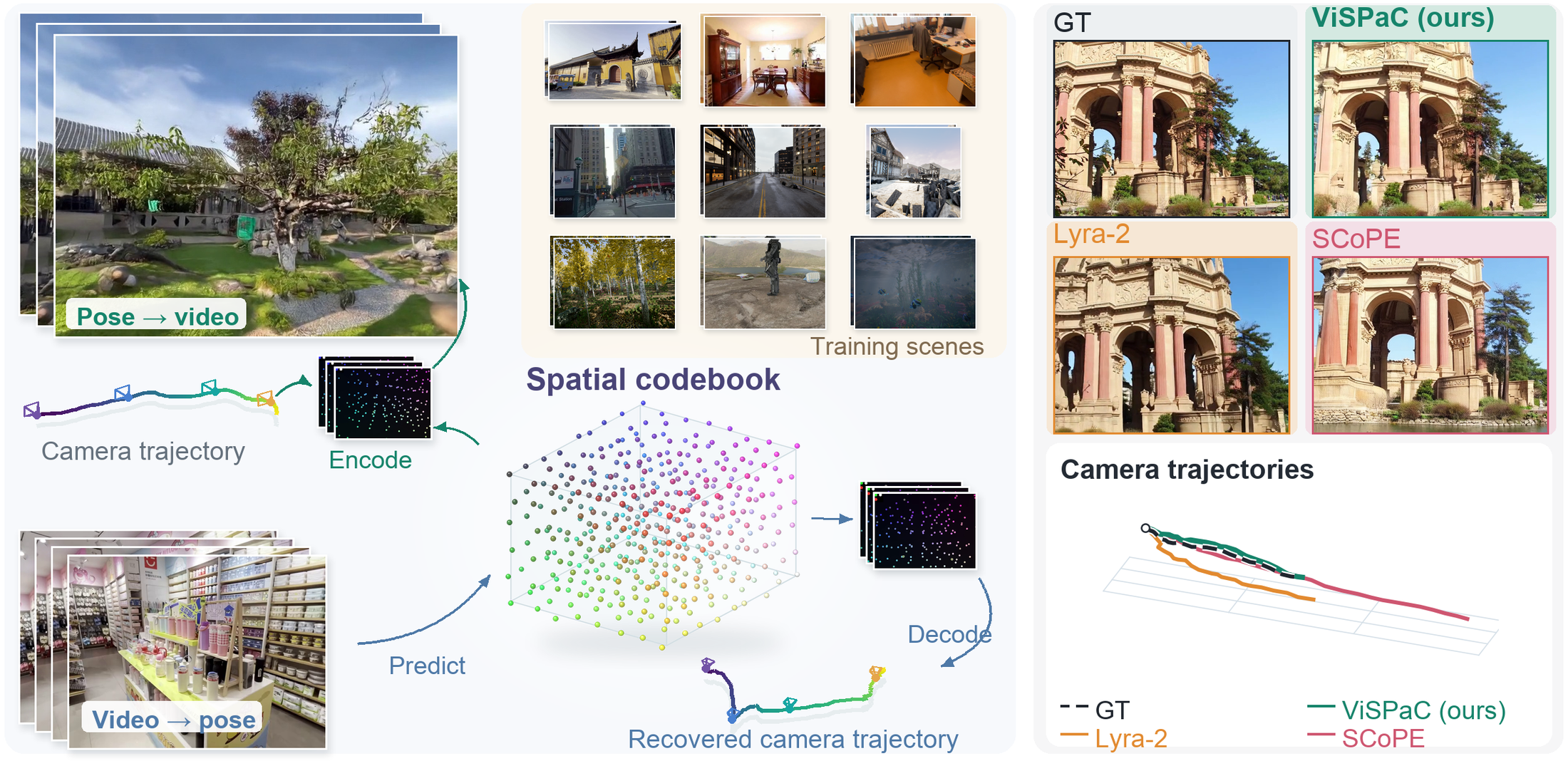}
  \caption{ViSPaC represents camera motion as evolving projections of colored landmarks in a synthetic 3D reference structure. Left: a shared model supports camera-controlled video generation and camera trajectory recovery from video. Center: the spatial codebook applies across diverse scenes without scene reconstruction; example training scenes are shown above. Right: generated views and estimated trajectories illustrate closer agreement with GT than Lyra-2~\citep{lyra2} and SCoPE~\citep{scope}.}
  \label{fig:teaser}
  \vspace{-5pt}
\end{figure}

\begin{abstract}
Camera encodings and scene geometry have enabled substantial progress in camera-controlled video generation. We view camera control as a representation problem of relating geometric motion to visual dynamics, and propose ViSPaC, a Visual Spatial Pose Codec for joint modeling of camera motion and video. ViSPaC represents camera trajectories as evolving projections of colored landmarks in a synthetic 3D reference structure. These projections expose the visual effects of camera motion, while landmark identities and image positions establish correspondences for geometric recovery, without requiring reconstruction of the underlying scene. We identify two coupled constraints on this representation: visual compression limits the number of reliably distinguishable landmark identities, while their spatial distribution determines coverage across camera views. ViSPaC separates color identity from spatial placement and uses a spatial codebook to adapt the reference structure's scale and layout within a limited identity budget. A shared video diffusion transformer models video and visual pose, supporting both camera-controlled generation and video-conditioned pose recovery. Controlled comparisons show that ViSPaC improves camera control and pose recovery over alternative representations, with further gains from its identity budget and spatial adaptation. On DL3DV and Tanks and Temples, ViSPaC outperforms both implicit camera-conditioning and explicit scene-geometry methods, reducing relative translation and rotation errors by an average of 24.7\% and 31.7\%, respectively, over the previous state of the art.
\par\noindent Project page: \url{https://amap-cvlab.github.io/ViSPaC/}
\end{abstract}

\section{Introduction}
\label{sec:intro}

Camera motion determines how a scene is observed over time, shaping viewpoint changes, image motion, and the visibility of scene content. Controlling camera motion in video generation enables users to prescribe how generated environments are explored and presented. Existing approaches incorporate camera geometry through several routes. Camera encodings supply pose information through ray features or geometry-aware attention~\citep{he2024cameractrl,cami2v,scope}. Approaches based on explicit scene geometry reconstruct observed content to provide target-view renderings or cross-view correspondences~\citep{gen3c,lyra2}. More recently, Rays as Pixels~\citep{rays_as_pixels} represents cameras as three-channel ray images, or raxels, and models them jointly with video in a shared visual latent space.

An accurate camera trajectory specifies how the observer moves, while a video model must realize this motion through changes in image content. The form of the camera representation determines how this geometric information is presented to the model. We view camera control as a representation problem of relating geometric motion to visual dynamics. Projecting a known 3D reference structure along a trajectory exposes changes in the positions and visibility of identifiable image elements, expressing camera motion in a form that can be modeled alongside video. The reference structure supplies these projection dynamics without requiring reconstruction of the depicted scene.

We introduce ViSPaC, a \emph{Visual Spatial Pose Codec} that implements this view using colored 3D landmarks (Figure~\ref{fig:teaser}). As the camera moves, the landmarks retain their color identities while their projections move across the image, expressing camera motion through the spatial patterns and temporal changes that video models are trained to process. Geometric readout connects this visual motion back to a camera trajectory: landmark colors identify known 3D points, and their image positions establish 2D--3D correspondences for pose recovery with known intrinsics. These correspondences provide an explicit route from a predicted visual-pose sequence to the geometry it represents.

A shared three-channel format establishes compatibility with a video model, but the organization of the visual signal determines how it expresses motion and preserves geometric information. For landmark-based visual pose encoding, we identify two coupled constraints. First, compression by a video VAE limits the number of reliably distinguishable color identities: adding landmarks narrows the color intervals separating them. Second, the spatial distribution of these landmarks determines their coverage across camera views. The identity constraint prevents coverage from being improved simply by adding ever more points, making the allocation of a limited set of landmarks a central design choice. ViSPaC therefore separates color identity from spatial placement. A spatial codebook adapts the reference structure's scale and layout to the trajectory within a limited identity budget, while preserving the mapping needed for geometric recovery.

With this codec, camera motion serves as a visual condition for video generation; predicting the same representation also enables geometric recovery. We encode video and pose with a shared video VAE and model their latent streams jointly in a diffusion transformer~\citep{peebles2023dit}. Our controlled comparisons show that ViSPaC improves control and pose recovery over alternative pose encodings, and that its limited identity budget and spatial adaptation contribute to these gains. On DL3DV and Tanks and Temples, the resulting model achieves state-of-the-art camera-control accuracy compared with both implicit camera-conditioning methods and approaches based on explicit scene geometry.

Our contributions are threefold:
\begin{itemize}
  \item We introduce ViSPaC, a visual pose codec that expresses camera motion through identifiable projections of a synthetic 3D reference structure, linking visual dynamics to explicit geometric correspondences without scene reconstruction.
  \item We identify the coupled constraints of landmark identity distinguishability and spatial coverage, and design a spatial codebook that separates color identity from spatial placement to accommodate different trajectories within a limited identity budget.
  \item ViSPaC achieves state-of-the-art camera-control accuracy against implicit conditioning and explicit scene-geometry approaches, with the same model also supporting video-conditioned pose recovery.
\end{itemize}

\section{Related Work}
\label{sec:related}

\paragraph{Camera conditioning in video diffusion.}
Camera control methods differ in their motion representations and integration into the generator. MotionCtrl~\citep{wang2023motionctrl} and CameraCtrl~\citep{he2024cameractrl} encode camera matrices and per-pixel Pl\"ucker rays, respectively, through conditioning modules. Geometry-aware attention incorporates camera relationships more directly: CamI2V~\citep{cami2v} uses epipolar attention, PRoPE~\citep{li2025cameras} encodes relative projective relationships in multi-view transformers, and SCoPE~\citep{scope} introduces camera-ray coordinates into video-transformer attention. A complementary direction expresses camera geometry as visual sequences. Rays as Pixels~\citep{rays_as_pixels} encodes cameras as three-channel ray images and models them jointly with video in a shared visual latent space. ViSPaC jointly models video and geometrically decodable landmark projections, addressing both identity distinguishability and spatial coverage.

\paragraph{Scene geometry for camera control.}
Reconstructed scene geometry provides target-view guidance by projecting observed content along a prescribed camera trajectory. ViewCrafter~\citep{yu2024viewcrafter}, Gen3C~\citep{gen3c}, and Uni3C~\citep{uni3c} use point-cloud renderings derived from input views or generated frames to guide video synthesis. Geometry also serves other roles in generation: Lyra-2~\citep{lyra2} uses per-frame geometry to retrieve relevant history and establish target-view correspondences, while RealCam-I2V~\citep{realcam_i2v} uses metric scene reconstruction for trajectory specification and scene-constrained noise shaping. ViSPaC instead expresses camera motion through a synthetic reference structure without reconstructing scene content.

\paragraph{Geometry from visual and generative models.}
Visual geometry models such as VGGT~\citep{wang2025vggt} and Depth Anything 3~\citep{lin2025depth} estimate cameras and scene geometry from images. Related efforts connect geometric inference with video generation: JOG3R~\citep{jog3r} jointly trains video generation and point-map reconstruction, while Geometry Forcing~\citep{geometry_forcing} aligns video-diffusion features with a pretrained geometric model. ViSPaC focuses on camera control through a geometrically decodable visual representation, which also supports trajectory recovery.

\section{Method}
\label{sec:method}

\subsection{Overview}
\label{sec:overview}
\label{sec:problem}

Given an initial image $I_0$ and a prescribed camera trajectory $G$, our primary task is \emph{pose-to-video} (P2V): generating an RGB video $V$ that follows the trajectory. The same model also supports \emph{video-to-pose} (V2P), recovering a camera trajectory $\hat G$ from an observed video $V$. We assume known camera intrinsics $K$ in both tasks.

For a video $V=\{I_t\}_{t=0}^{T-1}$, let $P_t\in\mathrm{SE}(3)$ denote its camera-to-world poses and $K=\{K_t\}_{t=0}^{T-1}$ its intrinsics. We express the trajectory $G=\{G_t\}_{t=0}^{T-1}$ in the coordinate system of the first camera:
\begin{equation}
G_t=P_0^{-1}P_t,\qquad G_0=\mathbf I_4.
\label{eq:relative-pose}
\end{equation}
Each $G_t$, with rotation $R_t$ and translation $\mathbf p_t$, maps points from camera $t$ to the first camera's coordinate system, preserving the input trajectory's translation units.

\begin{figure}[!t]
  \centering
  \includegraphics[width=\linewidth]{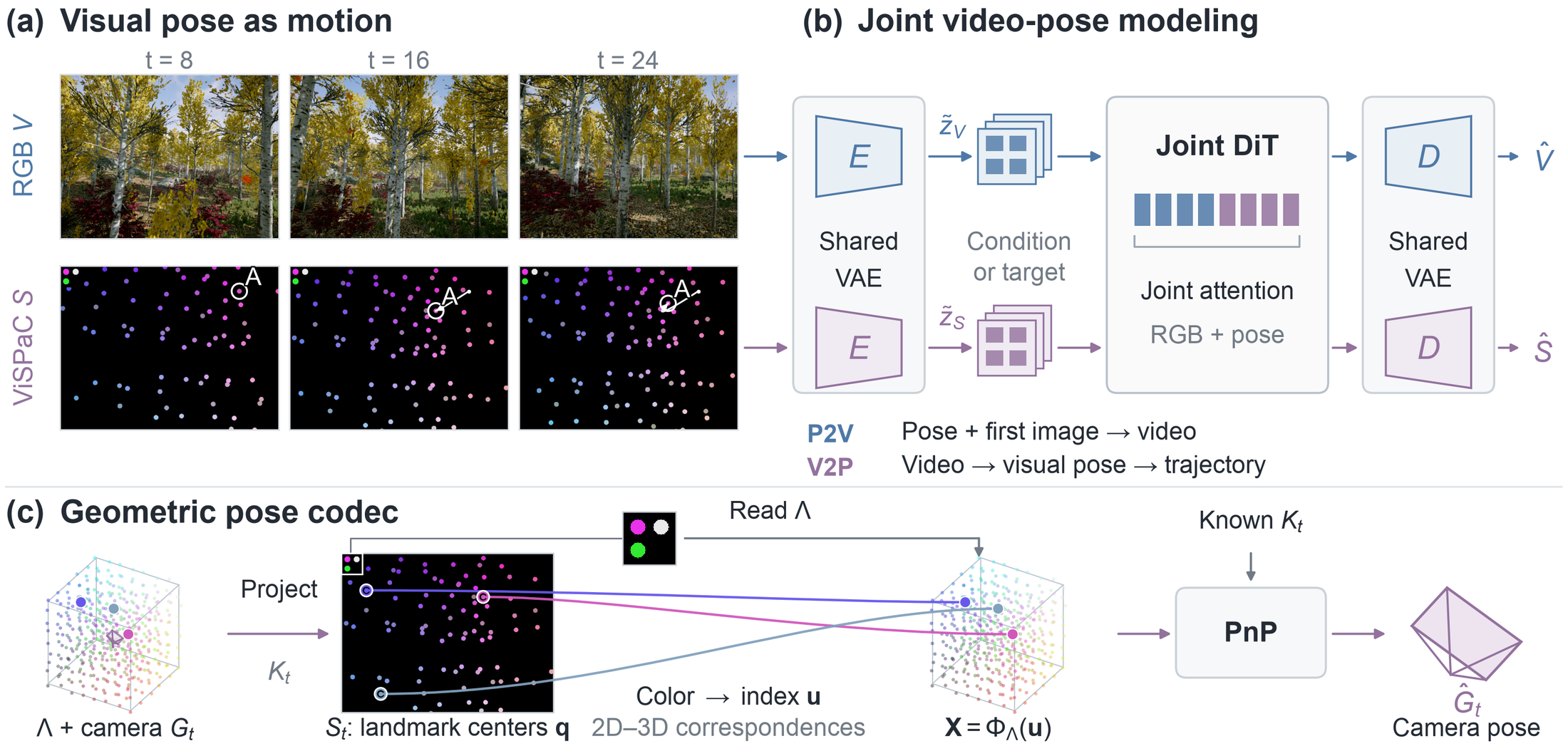}
  \caption{Overview of ViSPaC. (a) RGB video and visual pose follow the same camera trajectory; landmark A illustrates persistent identity across views. (b) A shared frozen Wan VAE~\citep{wan2025} encodes both streams for joint diffusion modeling, supporting camera-controlled generation and video-conditioned pose recovery. (c) Projecting the reference structure encodes a trajectory. For decoding, configuration markers specify the reference geometry, while landmark colors and projected centers establish 2D--3D correspondences for PnP with known intrinsics. Trails and connecting lines are illustrative overlays.}
  \label{fig:overview}
  \label{fig:pose-temporal}
\end{figure}

Figure~\ref{fig:overview} summarizes the framework. ViSPaC projects a synthetic 3D reference structure along $G$ to produce a three-channel visual-pose sequence $S=\{S_t\}_{t=0}^{T-1}$, matching the video's spatial resolution and temporal sampling (Figure~\ref{fig:overview}(a)). A shared frozen video VAE encodes video and visual pose into separate latent streams, which a diffusion transformer models jointly (Figure~\ref{fig:overview}(b)). Visual pose conditions P2V generation; for V2P, a geometric decoder converts predicted $\hat S$ into $\hat G$ using landmark correspondences and $K$ (Figure~\ref{fig:overview}(c)).

\subsection{Visual Pose Representation}
\label{sec:representation}

For a given spatial configuration $\Lambda$, ViSPaC pairs each landmark's RGB identity with a known 3D position and projects it along the camera trajectory.

\begin{figure}[!t]
  \centering
  \includegraphics[width=\linewidth]{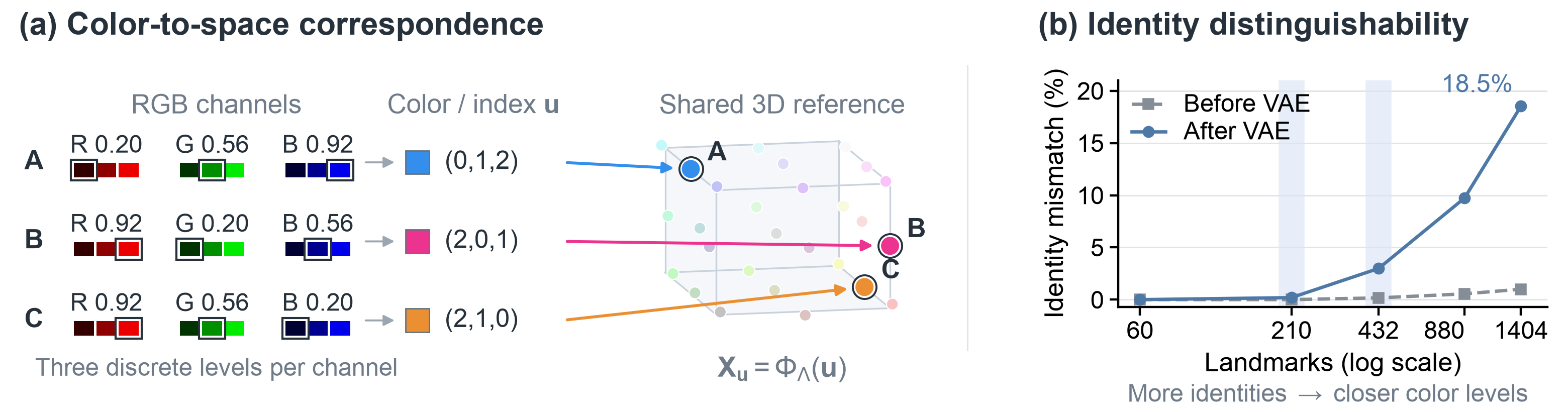}
  \caption{Landmark identity encoding and distinguishability. (a) Discrete RGB levels encode an index $\mathbf u$, which the spatial configuration $\Lambda$ maps to a 3D landmark. The schematic uses three levels per channel, with colors displayed in $[0,1]$. (b) Increasing the identity count narrows color intervals and increases identity mismatch after frozen Wan VAE reconstruction~\citep{wan2025}. Shading marks the grids used by ViSPaC.}
  \label{fig:identity-capacity}
\end{figure}

\paragraph{Landmark identities.}
We define a discrete index grid with dimensions $\mathbf n=(n_x,n_y,n_z)$. Each landmark has an index $\mathbf u=(u_x,u_y,u_z)$, where $0\leq u_a<n_a$ and $n_a\geq2$ for $a\in\{x,y,z\}$. Its RGB identity is
\begin{equation}
\mathbf c_{\mathbf u}=c_{\min}\mathbf1+(c_{\max}-c_{\min})\frac{\mathbf u}{\mathbf n-\mathbf1},
\label{eq:identity-code}
\end{equation}
where division is componentwise and $[c_{\min},c_{\max}]$ is the color-coding range. Each channel encodes one component of the discrete index. The spatial configuration assigns that index a 3D position $\mathbf X_{\mathbf u}=\Phi_\Lambda(\mathbf u)$ in the first-camera coordinate system (Figure~\ref{fig:identity-capacity}(a)). Color thus encodes identity, while $\Lambda$ determines its spatial location. Both positions and colors remain unchanged within a clip.

\paragraph{Projected visual motion.}
Using the camera convention in Section~\ref{sec:overview}, we transform each landmark into the camera coordinate system at time $t$ and project it to the image:
\begin{equation}
\mathbf x_{t,\mathbf u}=R_t^{\mathsf T}(\mathbf X_{\mathbf u}-\mathbf p_t),\qquad
\mathbf q_{t,\mathbf u}=\pi(K_t\mathbf x_{t,\mathbf u}),
\label{eq:render}
\end{equation}
where $\pi$ divides by the third coordinate to obtain the 2D image position $\mathbf q_{t,\mathbf u}$. As the camera moves, landmark colors preserve identity while projected positions and visibility change, expressing the trajectory as visual motion (Figure~\ref{fig:pose-temporal}(a)).

We rasterize visible landmarks as uniformly colored disks centered at their projections. Appendix~\ref{app:codec-rendering} details visibility, disk sizing, background, and configuration markers. The construction yields a visual-pose sequence $S=\mathcal R(G;K,\Lambda)$ with the video's spatial resolution and temporal sampling.

\paragraph{Identity distinguishability.}
The index grid provides $N=n_xn_yn_z$ identities. Within the fixed coding range, adjacent color levels in channel $a$ are separated by
\begin{equation}
\Delta c_a=\frac{c_{\max}-c_{\min}}{n_a-1}.
\label{eq:color-spacing}
\end{equation}
Increasing the number of levels supplies more landmarks but narrows the intervals that distinguish their identities. Perturbations introduced by visual reconstruction can then change the decoded index. A coarser grid gives greater color separation, at the cost of fewer potential geometric correspondences.

Figure~\ref{fig:identity-capacity}(b) measures this trade-off across five grid resolutions, before and after reconstruction by the frozen video VAE. After reconstruction, the aggregated identity mismatch rises from 0.2\% at 210 landmarks to 3.0\% at 432 and 18.5\% at 1,404. These measurements support limiting the identity count for our encoding and VAE; ViSPaC uses grids with 210 and 432 landmarks. Appendix~\ref{app:codec-constraints} specifies the probe, metric aggregation, and complete results.

\subsection{Spatial Adaptation and Geometric Recovery}
\label{sec:spatial-codebook}

Within the identity budget imposed by visual compression, expanding the reference structure increases landmark spacing. We therefore adapt its scale and layout to the camera path and projected coverage while preserving landmark identities.

\begin{figure}[!t]
  \centering
  \includegraphics[width=\linewidth]{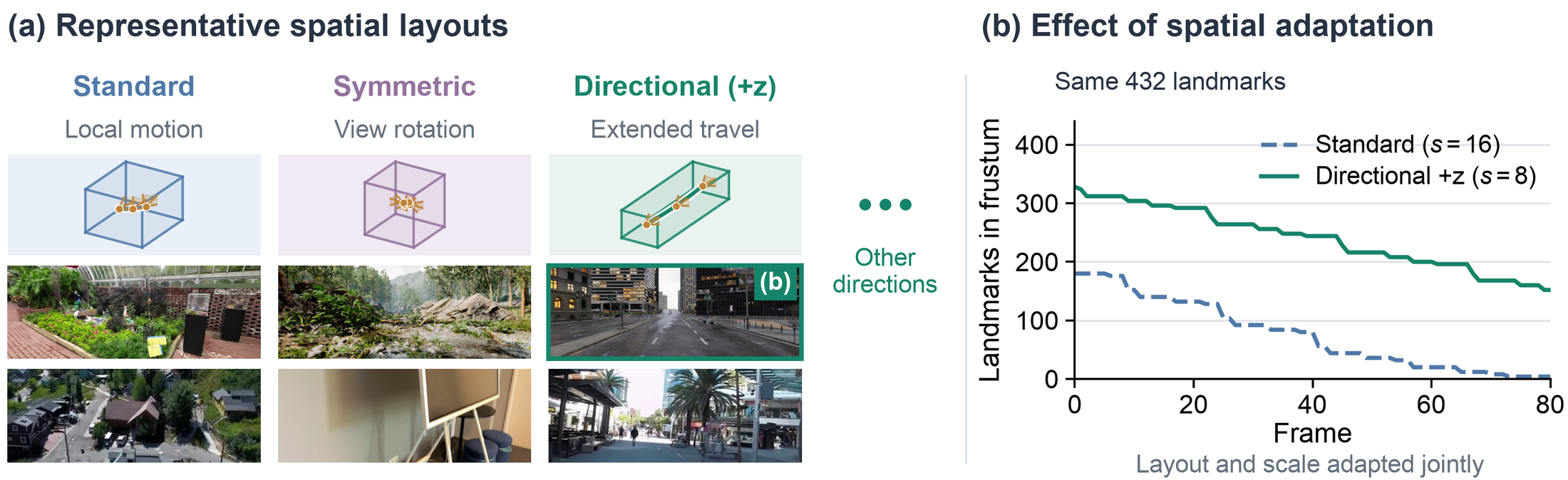}
  \caption{Spatial configurations and coverage. (a) Representative layouts with schematic camera paths and example scenes. (b) For the marked street example in (a), adapting layout and scale retains more landmark centers in the view frustum with the same 432 identities. Counts precede rasterization and occlusion.}
  \label{fig:spatial-coverage-analysis}
\end{figure}

\paragraph{Spatial configurations.}
We specify a configuration by $\Lambda=(s,\mathbf n,q)$, where $s$ sets the scale and $q$ indexes a layout with normalized origin $\mathbf b_q$ and span $\mathbf h_q$. The spatial mapping introduced in Section~\ref{sec:representation} is
\begin{equation}
\Phi_\Lambda(\mathbf u)=s\mathbf b_q+\mathbf u\odot\mathbf d+\boldsymbol\delta_{\Lambda,\mathbf u},
\qquad \mathbf d=\frac{s\mathbf h_q}{\mathbf n-\mathbf1},
\label{eq:lattice}
\end{equation}
where $\mathbf d$ gives the grid spacing and $\odot$ denotes componentwise multiplication. A deterministic perturbation $\boldsymbol\delta_{\Lambda,\mathbf u}$ breaks regular grid alignments and can be reproduced during decoding. At fixed $\mathbf n$, varying $s$ and $q$ redistributes the 3D landmarks without changing their RGB identities. Our codebook provides standard, symmetric, and directional layouts (Figure~\ref{fig:spatial-coverage-analysis}(a)); Appendix~\ref{app:spatial-construction} specifies their geometry and perturbations.

\paragraph{Trajectory-based selection.}
For each layout, we select a scale from the camera path and check coverage in sampled views. We prefer the standard layout when containment and coverage requirements hold. Selection uses only the trajectory and intrinsics, with a single configuration per clip. Appendix~\ref{app:configuration-selection} gives the criteria and fallback rule.

Along the forward-moving trajectory in Figure~\ref{fig:spatial-coverage-analysis}(b), adapting scale and layout increases the minimum number of landmark centers in the view frustum from 4 to 152 with the same 432 identities. Appendix~\ref{app:spatial-coverage} provides the coverage analysis protocol.

\paragraph{Geometric readout.}
An identity's 3D position depends on the configuration, so geometric recovery requires both landmark identities and their spatial configuration. ViSPaC encodes the scale, grid configuration, and layout in three colored markers within the visual-pose frames (Figure~\ref{fig:overview}(c)), allowing recovery of $\hat\Lambda$ from the signal itself. For each accepted landmark, its color determines a discrete index, its image position provides a 2D observation, and $\Phi_{\hat\Lambda}$ maps the index to the corresponding 3D point. These correspondences and the known intrinsics $K_t$ enable robust PnP estimation~\citep{ransac,sqpnp}. Inverting the estimated world-to-camera transform yields $\hat G_t$ in the coordinate frame and scale of the declared reference structure, following the convention in Section~\ref{sec:overview}. Appendix~\ref{app:geometric-decoding} specifies correspondence filtering and pose-estimation settings.

\subsection{Joint Modeling of Video and Pose}
\label{sec:model}
\label{sec:training}

\paragraph{Joint transformer.}
Following latent diffusion~\citep{rombach2022ldm}, the shared VAE yields $z_V=\mathcal E(V)$ and $z_S=\mathcal E(S)$ on matching spatiotemporal grids. Separate input and output projections connect these streams to a pretrained video transformer (Figure~\ref{fig:overview}(b)). Each block attends jointly over their tokens:
\begin{equation}
[H_V;H_S]=\operatorname{Attn}\!\left([Q_V;Q_S],[K_V;K_S],[V_V;V_S]\right),
\label{eq:joint-attention}
\end{equation}
where $[\cdot;\cdot]$ denotes token concatenation. Modality embeddings and spatiotemporal rotary embeddings~\citep{su2021roformer} distinguish streams and positions. Both streams receive text cross-attention and separate noise conditioning.

\paragraph{Training objective.}
P2V predicts RGB latents from visual pose; V2P reverses these roles. For target latents $z$ with $d$ entries, visual conditions $c$, text $y$, and Gaussian noise $\epsilon\sim\mathcal N(0,\mathbf I)$, flow matching~\citep{flow_matching} trains $v_\theta$ to predict velocity $\epsilon-z$. With $\sigma\in[0,1]$, we average squared error over tasks, noise levels, and samples:
\begin{equation}
\begin{aligned}
z^{\sigma}&=(1-\sigma)z+\sigma\epsilon,\\
\mathcal L&=\mathbb E_{(z,c,y),\sigma,\epsilon}\!\left[\frac{1}{d}\left\|v_{\theta}(z^{\sigma},c;\sigma,y)-(\epsilon-z)\right\|_2^2\right].
\end{aligned}
\label{eq:conditional-flow}
\end{equation}

\section{Experiments}
\label{sec:experiments}

\subsection{Experimental Setup}
\label{sec:setup}

\paragraph{Datasets.}
We train ViSPaC on approximately 121K clips from DL3DV~\citep{dl3dv}, RealEstate10K~\citep{realestate10k}, ScanNet++~\citep{scannetpp}, MatrixCity~\citep{matrixcity}, TartanAir v1 and v2~\citep{tartanair}, TartanGround~\citep{tartanground}, PointOdyssey~\citep{pointodyssey}, and Stereo4D~\citep{stereo4d}. We evaluate camera control on 110 held-out DL3DV clips for in-domain evaluation and 63 clips from Tanks and Temples (TNT)~\citep{tanks_temples} for out-of-domain evaluation. Training trajectories use an approximately metric scale; Appendix~\ref{app:datasets} details data preparation and evaluation splits.

\paragraph{Implementation details.}
We initialize the joint DiT from Wan2.2-TI2V-5B~\citep{wan2025} and use its frozen video VAE for both RGB and visual pose. We train for 30K steps, sampling P2V and V2P with equal probability, using the flow-matching objective with a noise-schedule shift factor of 5. Inference uses 50 UniPC sampling steps~\citep{unipc}. Appendix~\ref{app:implementation} provides further training and inference details.

\paragraph{Evaluation metrics.}
We report PSNR against target frames, excluding the conditioning frame. For camera following, frozen Depth Anything 3 (DA3)~\citep{lin2025depth} and ViPE~\citep{huang2025vipe} estimate trajectories from generated RGB. After Umeyama similarity alignment to the target~\citep{umeyama}, we compute absolute trajectory error (ATE) and consecutive-frame translation and rotation relative pose errors (RPE-t/RPE-r). We average RMSE over estimators and clips, with translation in meters and rotation in degrees. All methods share the evaluation clips and protocol. Appendix~\ref{app:evaluation-protocol} details the metrics and aggregation.

\begin{table}[!t]
  \caption{Camera control on DL3DV~\citep{dl3dv}. Geometry denotes scene reconstruction at inference. PSNR is in dB, ATE and RPE-t in meters, and RPE-r in degrees. Best results are bold and second-best underlined within each protocol; -- indicates an unevaluated setting.}
  \label{tab:camera-control-dl3dv}
  \centering
  \small
  \setlength{\tabcolsep}{3pt}
  \begin{tabular}{@{}llcccccccc@{}}
    \toprule
    & & \multicolumn{4}{c}{Standard clip (81 frames)} & \multicolumn{4}{c}{Short clip (16 frames)} \\
    \cmidrule(lr){3-6}\cmidrule(lr){7-10}
    Method & Geometry & PSNR$\uparrow$ & ATE$\downarrow$ & RPE-t$\downarrow$ & RPE-r$\downarrow$ & PSNR$\uparrow$ & ATE$\downarrow$ & RPE-t$\downarrow$ & RPE-r$\downarrow$ \\
    \midrule
    Gen3C & Explicit & 14.41 & 0.02214 & 0.01348 & 0.19338 & 18.35 & 0.01114 & 0.01396 & 0.19853 \\
    Uni3C & Explicit & 13.82 & 0.03172 & 0.01044 & 0.16471 & 17.30 & 0.01027 & 0.00894 & 0.16463 \\
    Lyra-2 & Explicit & \underline{14.67} & \underline{0.00986} & \underline{0.00561} & \underline{0.06589} & \underline{18.88} & \underline{0.00458} & \underline{0.00558} & \underline{0.06773} \\
    RealCam-I2V & Implicit & 12.75 & 0.08686 & 0.01692 & 0.20743 & 16.14 & 0.01687 & 0.01484 & 0.19170 \\
    CamI2V & Implicit & -- & -- & -- & -- & 16.23 & 0.00910 & 0.00793 & 0.15903 \\
    Geometry Forcing & Implicit & 11.28 & 0.03620 & 0.00837 & 0.12027 & 14.28 & 0.00793 & 0.00766 & 0.12411 \\
    SCoPE & Implicit & 11.62 & 0.09934 & 0.01643 & 0.31264 & 14.22 & 0.01502 & 0.01176 & 0.30439 \\
    \ours{} & Implicit & \textbf{15.90} & \textbf{0.00926} & \textbf{0.00361} & \textbf{0.04290} & \textbf{20.43} & \textbf{0.00340} & \textbf{0.00358} & \textbf{0.04753} \\
    \bottomrule
  \end{tabular}
\end{table}

\subsection{Camera Control}
\label{sec:p2v}

We compare with methods that use scene reconstruction at inference, including Gen3C~\citep{gen3c}, Uni3C~\citep{uni3c}, and Lyra-2~\citep{lyra2}, and methods evaluated without scene reconstruction, including RealCam-I2V~\citep{realcam_i2v}, Geometry Forcing~\citep{geometry_forcing}, and SCoPE~\citep{scope}. CamI2V~\citep{cami2v} is additionally evaluated on short clips. Standard clips contain 81 frames; short-clip evaluation uses CamI2V's 16-frame outputs and the first 16 frames of the other outputs, with trajectories re-estimated over this window. Appendices~\ref{app:baseline-adaptations} and~\ref{app:short-control} detail baseline configurations and the short-clip protocol.

\begin{table}[!t]
  \caption{Out-of-domain camera control on TNT~\citep{tanks_temples}. Units, geometry categories, and ranking conventions follow Table~\ref{tab:camera-control-dl3dv}.}
  \label{tab:camera-control-tnt}
  \centering
  \small
  \setlength{\tabcolsep}{3pt}
  \begin{tabular}{@{}llcccccccc@{}}
    \toprule
    & & \multicolumn{4}{c}{Standard clip (81 frames)} & \multicolumn{4}{c}{Short clip (16 frames)} \\
    \cmidrule(lr){3-6}\cmidrule(lr){7-10}
    Method & Geometry & PSNR$\uparrow$ & ATE$\downarrow$ & RPE-t$\downarrow$ & RPE-r$\downarrow$ & PSNR$\uparrow$ & ATE$\downarrow$ & RPE-t$\downarrow$ & RPE-r$\downarrow$ \\
    \midrule
    Gen3C & Explicit & 14.58 & 0.10222 & 0.02954 & 0.20067 & 18.94 & 0.01806 & 0.02342 & 0.19193 \\
    Uni3C & Explicit & 12.65 & 0.12173 & 0.03647 & 0.29874 & 16.07 & 0.01710 & 0.01638 & 0.19476 \\
    Lyra-2 & Explicit & \underline{15.45} & \underline{0.04791} & \underline{0.01669} & \underline{0.11433} & \underline{19.92} & \underline{0.01130} & \underline{0.01322} & \underline{0.09226} \\
    RealCam-I2V & Implicit & 13.20 & 0.15488 & 0.03872 & 0.17459 & 17.20 & 0.02968 & 0.03152 & 0.17068 \\
    CamI2V & Implicit & -- & -- & -- & -- & 15.33 & 0.02366 & 0.02029 & 0.38893 \\
    Geometry Forcing & Implicit & 10.80 & 0.17827 & 0.03891 & 0.26669 & 13.78 & 0.01834 & 0.02348 & 0.21313 \\
    SCoPE & Implicit & 11.74 & 0.18648 & 0.05537 & 0.35884 & 14.72 & 0.03054 & 0.02957 & 0.40124 \\
    \ours{} & Implicit & \textbf{15.76} & \textbf{0.03653} & \textbf{0.01440} & \textbf{0.08170} & \textbf{20.47} & \textbf{0.01032} & \textbf{0.01185} & \textbf{0.07470} \\
    \bottomrule
  \end{tabular}
\end{table}

\begin{figure}[!t]
  \centering
  \includegraphics[width=\linewidth]{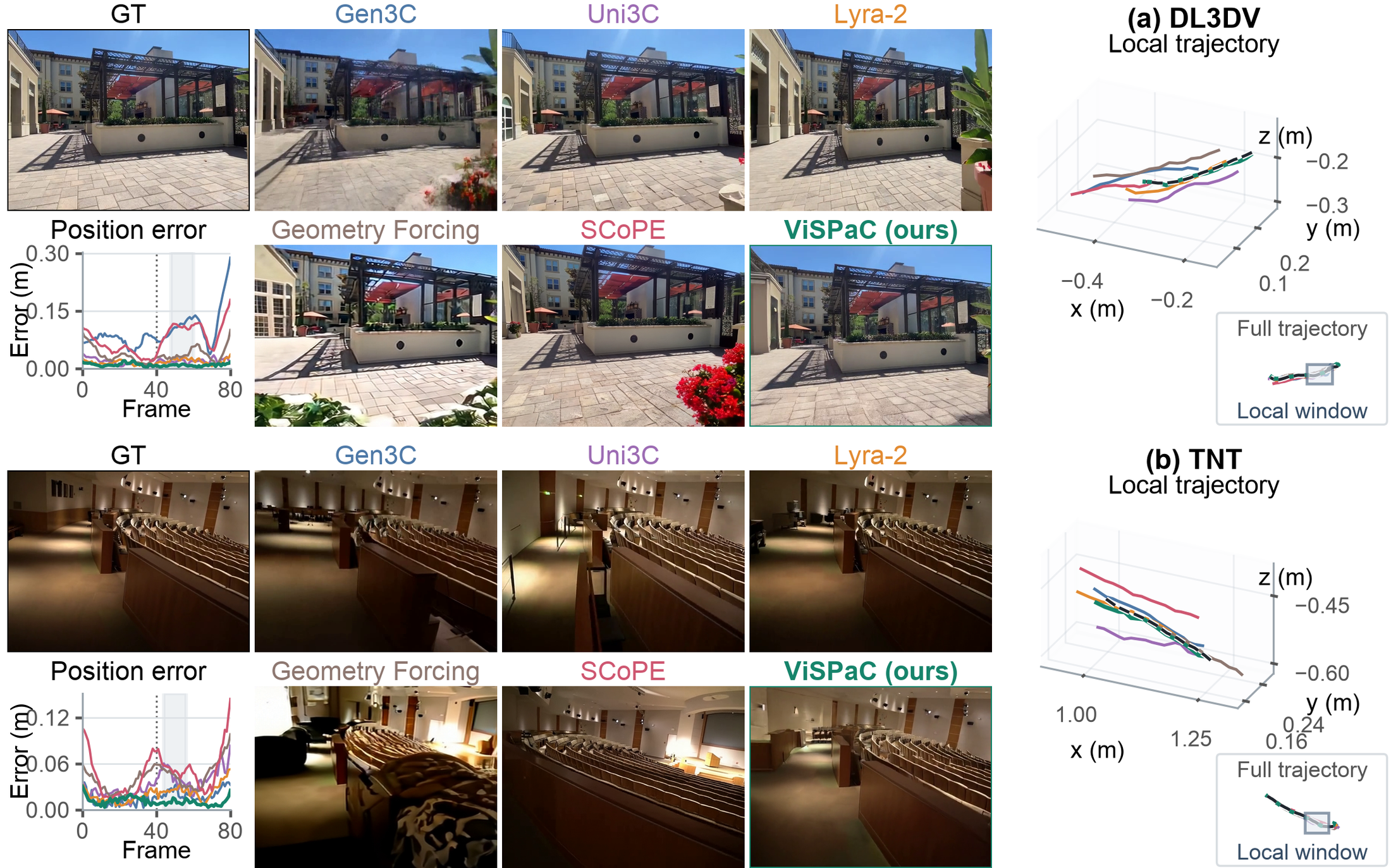}
  \caption{Camera control on DL3DV (top) and TNT (bottom) against prior methods~\citep{gen3c,uni3c,lyra2,geometry_forcing,scope}. Frames at $t=40$ accompany full-sequence position errors and enlarged camera paths, using DA3~\citep{lin2025depth} trajectories estimated from generated RGB. Dotted lines mark the displayed frame, shaded intervals select the enlarged segments, and dashed black paths denote GT.}
  \label{fig:camera-control-comparison}
\end{figure}

\paragraph{Quantitative comparison.}
Tables~\ref{tab:camera-control-dl3dv} and~\ref{tab:camera-control-tnt} show that ViSPaC achieves the lowest camera errors and highest PSNR across both datasets and clip lengths. Compared with Lyra-2, the strongest baseline in these comparisons, ViSPaC reduces standard-clip translation and rotation RPE on DL3DV by 35.7\% and 34.9\%, respectively, while improving PSNR by 1.23\,dB. On out-of-domain TNT, it reduces standard-clip ATE by 23.8\% and rotation RPE by 28.5\%, showing that the control advantage extends beyond the training domain. The short-clip results, which also include CamI2V, show that the advantage is present over a shorter evaluation window. Together, these results demonstrate accurate camera following and improved pixel fidelity using a synthetic reference structure, without inference-time scene reconstruction. Appendix~\ref{app:additional-camera-control} reports results by pose estimator.

\paragraph{Qualitative comparison.}
Figure~\ref{fig:camera-control-comparison} shows how camera-following differences appear in the generated views. In the courtyard, methods differ in the projected positions of the canopy and planter; in the auditorium, differences are visible in the aisle and seating layout. ViSPaC more closely reproduces the target viewpoints in both examples, consistent with its low position errors over the sequence and close agreement with the target in the enlarged trajectory segments. These comparisons illustrate why recognizable scene content alone does not establish accurate camera control: the spatial arrangement of that content must also follow the prescribed viewpoint.

\subsection{Pose Representation and Codec Design Ablations}
\label{sec:ablation}

All configurations train for 10K steps on the same 10K-clip subset of the 121K training mixture and are evaluated on DL3DV (Table~\ref{tab:ablation}). Generation follows Section~\ref{sec:setup}; pose readout uses joint relative-pose AUC at $15^\circ$ and $30^\circ$, following VGGT~\citep{wang2025vggt}. Appendix~\ref{app:ablation-protocol} details the protocol.

\paragraph{Pose representation.}
Within our joint modeling framework, we compare ViSPaC with raw numerical pose tokens and the three-channel Raxel representation~\citep{rays_as_pixels}. Raw pose provides a numerical encoding baseline, while Raxel tests an alternative geometry encoding in a visual format. ViSPaC achieves the best generation and readout scores. Compared with Raxel, rotation RPE decreases from $0.399^\circ$ to $0.070^\circ$, and AUC@30 increases from 52.86 to 66.44. Raxel reduces camera-control errors relative to raw pose but does not improve readout AUC, showing that a three-channel format alone does not ensure better performance in both directions. These gains support identifiable landmark projections for control and readout.

\begin{figure}[!t]
  \centering
  \includegraphics[width=\linewidth]{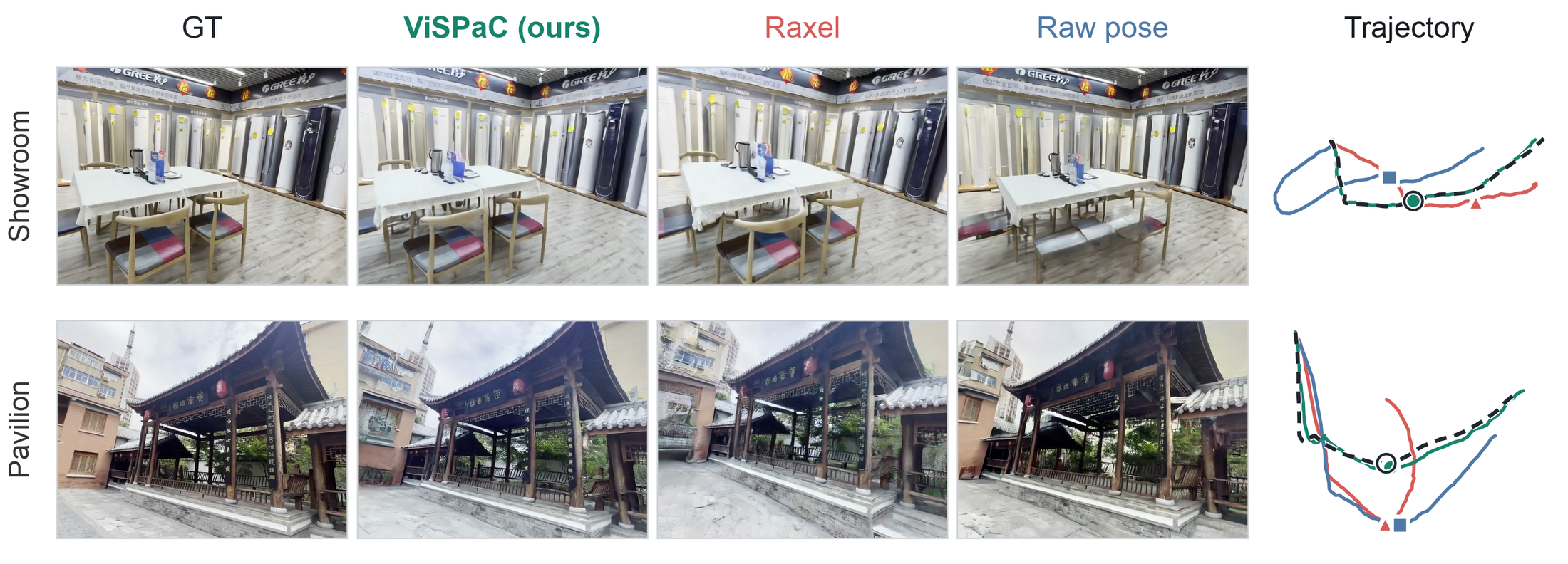}
  \caption{Pose representation comparison on Showroom (top) and Pavilion (bottom) at $t=48$, with Raxel~\citep{rays_as_pixels} and raw pose. DA3~\citep{lin2025depth} paths from generated RGB share a projection, scale, and starting origin per scene. Dashed black denotes GT; markers locate the displayed frame.}
  \label{fig:ablation-p2v}
\end{figure}

Figure~\ref{fig:ablation-p2v} shows closer target-view agreement for ViSPaC in both scenes; its estimated camera paths also follow GT more closely than those of Raxel and raw pose.

\begin{table}[!t]
  \caption{Pose representation and ViSPaC design ablations on DL3DV~\citep{dl3dv}. All configurations share the joint framework and training protocol. ViSPaC variants increase the identity count or remove spatial adaptation. Best results are bold.}
  \label{tab:ablation}
  \centering
  \small
  \setlength{\tabcolsep}{4pt}
  \begin{tabular}{@{}lcccccc@{}}
    \toprule
    & \multicolumn{4}{c}{Generation} & \multicolumn{2}{c}{Readout} \\
    \cmidrule(lr){2-5} \cmidrule(lr){6-7}
    Configuration & PSNR$\uparrow$ & ATE$\downarrow$ & RPE-t$\downarrow$ & RPE-r$\downarrow$ & AUC@15$\uparrow$ & AUC@30$\uparrow$ \\
    \midrule
    \multicolumn{7}{@{}l}{\emph{Pose representations}} \\
    Raw pose & 12.40 & 0.1161 & 0.0201 & 0.465 & 30.60 & 53.01 \\
    Raxel & 12.35 & 0.0922 & 0.0168 & 0.399 & 26.18 & 52.86 \\
    \midrule
    \multicolumn{7}{@{}l}{\emph{ViSPaC variants}} \\
    1,404 identities & 13.58 & 0.0398 & 0.0087 & 0.121 & 36.40 & 58.20 \\
    w/o spatial adaptation & 13.89 & 0.0285 & 0.0067 & 0.086 & 43.10 & 63.80 \\
    \midrule
    \textbf{ViSPaC (full)} & \textbf{14.10} & \textbf{0.0227} & \textbf{0.0056} & \textbf{0.070} & \textbf{46.55} & \textbf{66.44} \\
    \bottomrule
  \end{tabular}
\end{table}

\paragraph{Codec design.}
We increase the grid to 1,404 identities or fix the spatial scale and layout while retaining the other design choices. The larger grid tests whether additional landmarks compensate for reduced color separation. Fixing scale and layout tests the value of redistributing a limited identity set across camera views. Both variants underperform full ViSPaC in generation and readout, supporting the contributions of identity budget and spatial allocation. Without spatial adaptation, ATE rises from 0.0227 to 0.0285. These comparisons highlight two distinct aspects of codec design: how many landmark identities the visual representation can distinguish, and where those landmarks are placed in space. Increasing the identity count does not necessarily improve the representation, while retaining the same identities does not eliminate the need for spatial adaptation. The two choices therefore need to be considered together when constructing visual pose signals for camera control.

\section{Conclusion}
\label{sec:conclusion}

We introduced ViSPaC, a visual pose codec that expresses camera motion through identifiable projections of a synthetic 3D reference structure. By separating color identity from spatial allocation, it addresses coupled constraints on identity distinguishability under visual compression and coverage across views. ViSPaC achieves state-of-the-art camera control on in-domain and out-of-domain benchmarks, while also enabling video-conditioned pose recovery. Controlled comparisons support the representation and its choices of identity budget and spatial allocation. These findings highlight the importance of organizing visual pose to connect camera motion with video dynamics.

\clearpage

\subsubsection*{Reproducibility statement}
Section~\ref{sec:method} describes the ViSPaC representation and joint modeling framework, with detailed codec construction and decoding procedures in Appendix~\ref{app:codec-construction}. Appendix~\ref{app:datasets} documents the training data composition, preprocessing, scale alignment, and evaluation splits. Appendix~\ref{app:implementation} provides the model configuration and training and inference settings, while Appendices~\ref{app:evaluation-protocol}--\ref{app:ablation-protocol} specify the evaluation metrics, baseline configurations, and ablation protocols. Appendix~\ref{app:representation-analyses} describes the analyses of landmark identity distinguishability under visual compression and projected spatial coverage.

\subsubsection*{Ethics statement}
This work studies camera representation for controllable video generation. Generated videos can be used to create misleading depictions of events or places. Outputs should be identified as synthetic when presented outside research evaluation.

\subsubsection*{AI use statement}
AI tools were used for writing assistance and literature/name checks under human direction. All technical claims, experiments, and final text are the authors' responsibility.

\bibliographystyle{iclr2027_conference}
\bibliography{references}

\appendix
\suppressfloats[t]

\subsubsection*{Appendix: Supplementary Material}

\section{Codec Construction and Decoding}
\label{app:codec-construction}

We use the first-camera coordinate system and camera-to-world poses $G_t=(R_t,\mathbf p_t)$ defined in Section~\ref{sec:overview}. Pixel coordinates follow the OpenCV convention, with the camera axes pointing right, down, and forward.

\subsection{Landmark Identities and Spatial Codebook}
\label{app:spatial-construction}

\paragraph{Identity grid.}
We use $[c_{\min},c_{\max}]=[-0.6,0.84]$ within the VAE input range $[-1,1]$. The sparse grid has dimensions $(6,5,7)$ and 210 identities; the dense grid has dimensions $(8,6,9)$ and 432 identities. Grid selection is specified in Appendix~\ref{app:configuration-selection}.

\paragraph{Spatial codebook.}
Table~\ref{tab:spatial-codebook} lists the normalized origin $\mathbf b_q$ and span $\mathbf h_q$ of the eight layouts. The scale is selected from $\mathcal S=\{0.5,1,2,4,8,16\}$ and multiplies both quantities. All coordinates use the input trajectory's translation units.

We perturb each grid point by a deterministic offset bounded by 15\% of the spacing along each axis to reduce regular grid alignments. The offsets are reproduced during decoding, ensuring identical reference geometry at both ends.

\subsection{Trajectory-Dependent Configuration Selection}
\label{app:configuration-selection}

During encoding, we use the trajectory $G$ and intrinsics $K$ to select the grid density and disk size, followed by the spatial scale and layout. This yields a configuration $\Lambda=(s,\mathbf n,q)$ and a disk-size parameter $\rho$ for the clip.

\paragraph{Grid density and disk size.}
We use larger disks and a sparser grid for clips with larger rotational motion. To set these parameters, we measure the mean inter-frame rotation angle scaled by the mean horizontal focal length:
\begin{equation}
v=\frac{\bar f_x}{T-1}\sum_{t=0}^{T-2}
\arccos\!\left(\operatorname{clip}\!\left(
\frac{\operatorname{tr}(R_t^{\mathsf T}R_{t+1})-1}{2},-1,1\right)\right),
\qquad \bar f_x=\frac{1}{T}\sum_{t=0}^{T-1}f_{x,t}.
\label{eq:appendix-motion-proxy}
\end{equation}
The scalar $v$ is a rotation-based image-motion proxy in pixels per frame. The minimum disk radius is
\begin{equation}
\rho=\operatorname{clip}\bigl(5+0.3(v-2),5,11\bigr)\ \text{pixels}.
\label{eq:appendix-radius-selection}
\end{equation}
We use $\mathbf n=(8,6,9)$ when $\rho<9$ and $(6,5,7)$ otherwise. Subsequent layout comparisons use the same grid and color identities.

\paragraph{Spatial configuration selection.}
For each layout $q$, we select the smallest scale $s_q\in\mathcal S$ that accommodates the camera path with a spatial margin and provides a minimum forward extent. This limits landmark spacing at the fixed identity count. The conditions are, componentwise for all frames,
\begin{equation}
s_q(\mathbf b_q+0.5\mathbf1)\leq1.3\mathbf p_t
\leq s_q(\mathbf b_q+\mathbf h_q-0.5\mathbf1),
\qquad s_q(b_{q,z}+h_{q,z})\geq4.
\label{eq:appendix-scale-selection}
\end{equation}
The containment inequalities expand camera-center offsets by 1.3 and reserve a $0.5s_q$ inset along each axis. The forward-extent floor uses the input translation units.

Coverage is measured by projecting unperturbed grid centers at frames $0,4,8,\ldots$ using $K_0$. For an image of width $W$ and height $H$, we count centers with camera depth greater than $0.25$ and image coordinates in $[0,W)\times[0,H)$, before rasterization, occlusion, and configuration-marker overlays.

Algorithm~\ref{alg:configuration-selection} specifies scale selection and candidate ranking, including the fallback rules. The selected configuration remains fixed throughout the clip.

\begin{table}[t]
  \caption{ViSPaC spatial codebook in the first-camera coordinate system. Multiplying the origin and span by $s\in\mathcal S$ specifies the reference volume; grid dimensions determine the landmark spacing within it.}
  \label{tab:spatial-codebook}
  \centering
  \small
  \begin{tabular}{rlll}
    \toprule
    $q$ & Layout & Origin $\mathbf b_q$ & Span $\mathbf h_q$ \\
    \midrule
    0 & Standard & $(-3.5,-2.5,-2)$ & $(7,5,8)$ \\
    1 & Symmetric & $(-4,-4,-4)$ & $(8,8,8)$ \\
    2 & Extended $+x$ & $(-2,-3.5,-2.5)$ & $(22,7,5)$ \\
    3 & Extended $-x$ & $(-20,-3.5,-2.5)$ & $(22,7,5)$ \\
    4 & Extended $+y$ & $(-3.5,-2,-2.5)$ & $(7,22,5)$ \\
    5 & Extended $-y$ & $(-3.5,-20,-2.5)$ & $(7,22,5)$ \\
    6 & Extended $+z$ & $(-3.5,-2.5,-2)$ & $(7,5,22)$ \\
    7 & Extended $-z$ & $(-3.5,-2.5,-20)$ & $(7,5,22)$ \\
    \bottomrule
  \end{tabular}
\end{table}

\begin{algorithm}[t]
\caption{Trajectory-dependent spatial configuration selection}
\label{alg:configuration-selection}
\KwIn{Trajectory $\{R_t,\mathbf p_t\}_{t=0}^{T-1}$ and intrinsics $\{K_t\}_{t=0}^{T-1}$}
\KwOut{Configuration $\Lambda=(s,\mathbf n,q)$ and disk-size parameter $\rho$}
Compute $v$ and $\rho$ using Eqs.~\eqref{eq:appendix-motion-proxy}--\eqref{eq:appendix-radius-selection}\;
Set $\mathbf n=(8,6,9)$ if $\rho<9$, otherwise $(6,5,7)$\;
\For{$q=0,\ldots,7$}{
Select the smallest $s_q\in\mathcal S$ satisfying Eq.~\eqref{eq:appendix-scale-selection}; use $16$ if none exists\;
Set $\mathbf d_q=s_q\mathbf h_q/(\mathbf n-\mathbf1)$\;
Project unperturbed centers at frames $0,4,8,\ldots$ using $K_0$\;
Set $a_q=1$ if containment holds and each sampled view contains at least 12 centers; otherwise $a_q=0$\;
Set $\mathbf k_q=(1-a_q,\mathbb{1}[q\ne0],\max_a d_{q,a},q)$\;
}
Choose $q^\star$ with the lexicographically smallest $\mathbf k_q$\;
\Return{$\Lambda=(s_{q^\star},\mathbf n,q^\star)$ and $\rho$}\;
\end{algorithm}

\subsection{Rendering and Configuration Encoding}
\label{app:codec-rendering}

\paragraph{Landmark rasterization.}
We project the reference landmarks using the per-frame intrinsics $K_t$ and Eq.~\eqref{eq:render}, discarding points with camera depth $z_{t,\mathbf u}\leq0.25$. Each remaining landmark whose disk intersects the image is rendered as an opaque disk in its assigned identity color. The clip-level parameter $\rho$ selected in Appendix~\ref{app:configuration-selection} sets the minimum radius; the radius of each projected landmark varies with depth as
\begin{equation}
r_{t,\mathbf u}=\operatorname{clip}\left(\frac{1.4\rho}{z_{t,\mathbf u}},\rho,2\rho\right),
\label{eq:appendix-disk-radius}
\end{equation}
where depth is expressed in the input trajectory's translation units. Disks are drawn from far to near, so nearer landmarks occlude farther ones. Background values lie in $[-1,-0.85]$, below the foreground threshold used for landmark extraction.

\paragraph{Configuration markers.}
To let the decoder reconstruct the reference geometry, we encode the scale, grid choice, and layout as three fixed-position color markers. We reserve a black $64\times64$ region in the top-left corner and draw radius-9-pixel disks at $(18,18)$, $(46,18)$, and $(18,46)$, respectively, after rendering the landmarks.

Using the identity color bounds $c_{\min}$ and $c_{\max}$, we define the ordered configuration palette
\begin{equation}
\begin{split}
\mathcal C=\bigl(& (c_{\max},c_{\min},c_{\min}),
                  (c_{\min},c_{\max},c_{\min}),
                  (c_{\min},c_{\min},c_{\max}),\\
                & (c_{\max},c_{\max},c_{\min}),
                  (c_{\max},c_{\min},c_{\max}),
                  (c_{\min},c_{\max},c_{\max}),\\
                & (c_{\max},c_{\max},c_{\max}),(-0.1,-0.1,-0.1)\bigr).
\end{split}
\label{eq:appendix-config-palette}
\end{equation}
With zero-based indexing, the six scales in ascending order use $\mathcal C_0,\ldots,\mathcal C_5$; the dense and sparse grids use $\mathcal C_6$ and $\mathcal C_7$; and layout $q$ uses $\mathcal C_q$. The same three markers are repeated in every frame of the clip.

\subsection{Correspondence Extraction and Pose Recovery}
\label{app:geometric-decoding}

\paragraph{Configuration readout.}
We recover the scale, grid choice, and layout from the three markers defined in Appendix~\ref{app:codec-rendering}. At each marker location, we take the componentwise median RGB value in a centered $9\times9$ window and select the nearest codeword in the corresponding palette by Euclidean distance. The resulting configuration $\hat\Lambda$ reconstructs the reference landmarks, including their deterministic perturbations. The marker region is excluded from subsequent landmark extraction.

\paragraph{Landmark extraction.}
We extract candidate disks from the foreground and filter components whose size or shape makes their centers unreliable. Foreground pixels have a maximum RGB channel greater than $-0.75$ and are grouped into 8-connected components. We reject components with area outside $[8,1200]$ pixels, those touching the image boundary, and those with area below $0.55\pi r_{\mathrm{enc}}^2$, where $r_{\mathrm{enc}}$ is the minimum enclosing-circle radius.

For each retained component, let $D(\mathbf q)$ denote its interior Euclidean distance transform. Its image center is the weighted mean $\sum_{\mathbf q}D(\mathbf q)\mathbf q/\sum_{\mathbf q}D(\mathbf q)$, giving greater weight to interior pixels. We estimate its identity color by the componentwise median over core pixels satisfying $D(\mathbf q)\geq0.6\max D$, reducing the influence of boundary color mixing.

\paragraph{Identity matching.}
We convert each observed color $\hat{\mathbf c}$ to a landmark index by inverting Eq.~\eqref{eq:identity-code} and rounding to the nearest color levels:
\begin{equation}
\boldsymbol\eta=\frac{\hat{\mathbf c}-c_{\min}\mathbf1}{c_{\max}-c_{\min}}
\odot(\hat{\mathbf n}-\mathbf1),
\qquad \hat{\mathbf u}=\operatorname{round}(\boldsymbol\eta).
\label{eq:appendix-identity-decoding}
\end{equation}
Indices outside the decoded grid and matches with $\|\boldsymbol\eta-\hat{\mathbf u}\|_\infty>0.42$ are discarded. Each accepted index identifies the 3D point $\Phi_{\hat\Lambda}(\hat{\mathbf u})$, which is paired with the component's image center to form a 2D--3D correspondence.

\paragraph{Pose estimation.}
Using the supplied intrinsics $K_t$ and a pinhole camera model without lens distortion, we estimate pose from at least four correspondences with SQPnP inside RANSAC~\citep{ransac,sqpnp}. We use a 4-pixel reprojection threshold, 2,000 iterations, and confidence 0.9999. Estimates with at least four inliers are refined by Levenberg--Marquardt minimization of their reprojection errors.

\section{Experimental Setup and Evaluation}
\label{app:experimental-details}

\subsection{Datasets and Preprocessing}
\label{app:datasets}

\paragraph{Training data.}
The training mixture contains 121,255 clips after preprocessing and filtering from the datasets listed in Section~\ref{sec:setup}. Each example pairs RGB frames and a text description with camera parameters and the corresponding visual-pose sequence. The DL3DV-Evaluation split and TNT are excluded from training.

\paragraph{Near-metric scale alignment.}
DL3DV uses approximately metric trajectories estimated by ViPE~\citep{huang2025vipe}. For RealEstate10K~\citep{realestate10k} and Stereo4D~\citep{stereo4d}, we rescale source translations using a metric Depth Anything 3 model~\citep{lin2025depth}. The remaining datasets retain their provided metric annotations.

For each source sequence, let $\mathbf p_t^{\mathrm{src}}$ and $\mathbf p_t^{\mathrm{DA3}}$ denote translations relative to the first camera in the source and DA3 trajectories. We estimate one positive scale factor
\begin{equation}
\alpha=\operatorname{median}_{t\in\mathcal J}
\frac{\|\mathbf p_t^{\mathrm{DA3}}\|_2}{\|\mathbf p_t^{\mathrm{src}}\|_2},
\qquad \mathbf p_t=\alpha\mathbf p_t^{\mathrm{src}},
\label{eq:training-metric-alignment}
\end{equation}
where $\mathcal J$ contains frames whose source displacement exceeds 5\% of the sequence's maximum displacement. We require at least ten such frames to estimate the factor; low-motion sequences without a stable estimate retain their source scale. Sequences with unusable predictions or severe disagreement between source and DA3 motion magnitudes are excluded.

\paragraph{Video and camera preprocessing.}
Training clips contain 81 temporally matched RGB and camera frames at $480\times640$. Intrinsics are adjusted consistently with image resizing and cropping. We express the scale-aligned poses in the first-camera coordinate system using Eq.~\eqref{eq:relative-pose}, then render ViSPaC from these poses and the adjusted intrinsics.

\paragraph{Evaluation clips.}
For in-domain evaluation, we use all 55 scenes of the official DL3DV-Evaluation split, which is disjoint from DL3DV-10K~\citep{dl3dv}. Each scene contributes two non-overlapping 81-frame clips: the middle clip and an earlier clip at the quarter position of the chronologically ordered complete clips, yielding 110 clips. For out-of-domain evaluation, we use 21 scenes from Tanks and Temples (TNT)~\citep{tanks_temples}: seven from its training subset, eight from its intermediate subset, and six from its advanced subset. Three fixed clips per scene yield 63 evaluation clips. All methods receive the same clips and target trajectories.

\subsection{Model Training and Inference}
\label{app:implementation}
\label{sec:implementation}

\paragraph{Model and training.}
We initialize the RGB--pose transformer from Wan2.2-TI2V-5B~\citep{wan2025} and freeze the shared video VAE. The first six transformer blocks use stream-specific query/key/value, attention-output, and feed-forward projections; later blocks share these projections. We train for 30K steps with AdamW~\citep{loshchilov2019adamw}, a global batch size of 128, and a base learning rate of $4\times10^{-5}$ using the DeepSpeed WarmupDecayLR schedule. P2V and V2P batches are sampled with equal probability. The flow-matching noise schedule uses a shift factor of 5, as in Section~\ref{sec:setup}.

\paragraph{Inference.}
ViSPaC generates 81-frame clips at $480\times640$ using 50 UniPC steps~\citep{unipc} and classifier-free guidance 1.0. For camera-controlled generation, the visual-pose latents and first RGB latent remain fixed while the target RGB latents are initialized with Gaussian noise and iteratively denoised. For video-conditioned pose recovery, the RGB video conditions the generation of a ViSPaC sequence, which is decoded into camera poses using the geometric readout in Appendix~\ref{app:geometric-decoding}. If direct readout fails, we retry generation with a synthetic first-frame visual pose fixed, testing codebook configurations from the standard layout and using the first-frame configuration for sequence decoding.

\subsection{Camera-Control Evaluation}
\label{app:evaluation-protocol}

\paragraph{Camera following.}
Frozen Depth Anything 3 (DA3)~\citep{lin2025depth} and ViPE~\citep{huang2025vipe} independently estimate camera trajectories from generated RGB. For each estimator and clip, we fit an Umeyama similarity transform~\citep{umeyama} between the estimated and target camera centers and apply it to the estimated trajectory. Let $\tilde G_t$ and $G_t^\star$ denote the aligned and target camera-to-world poses, with camera centers $\tilde{\mathbf p}_t$ and $\mathbf p_t^\star$. For a clip of $T$ frames, absolute trajectory error is
\begin{equation}
e_t=\|\tilde{\mathbf p}_t-\mathbf p_t^\star\|_2,
\qquad \operatorname{ATE}=\sqrt{\frac{1}{T}\sum_{t=0}^{T-1}e_t^2}.
\label{eq:appendix-ate}
\end{equation}
Relative pose errors compare consecutive-frame motions. We define
\begin{equation}
\begin{aligned}
\Delta\tilde G_t&=\tilde G_t^{-1}\tilde G_{t+1},
&\Delta G_t^\star&=(G_t^\star)^{-1}G_{t+1}^\star,\\
E_t&=(\Delta G_t^\star)^{-1}\Delta\tilde G_t,
&t&=0,\ldots,T-2.
\end{aligned}
\label{eq:appendix-relative-error}
\end{equation}
Writing $E_t$ as a rotation $R_{E,t}$ and translation $\mathbf p_{E,t}$, we compute
\begin{equation}
\begin{aligned}
\operatorname{RPE\text{-}t}&=\sqrt{\frac{1}{T-1}\sum_{t=0}^{T-2}\|\mathbf p_{E,t}\|_2^2},\\
\operatorname{RPE\text{-}r}&=\sqrt{\frac{1}{T-1}\sum_{t=0}^{T-2}\theta(R_{E,t})^2},
\end{aligned}
\label{eq:appendix-rpe}
\end{equation}
where $\theta(R)$ is the geodesic rotation angle in degrees. ATE and RPE-t are reported in meters. Similarity alignment removes global scale discrepancies, so these metrics evaluate aligned camera following rather than absolute metric-scale recovery.

\paragraph{Appearance and aggregation.}
We compute PSNR, SSIM~\citep{wang2004ssim}, and LPIPS~\citep{zhang2018lpips} against the target RGB frames at a common $480\times640$ resolution and average over frames $1,\ldots,T-1$, excluding the conditioning frame. LPIPS uses the AlexNet backbone. For each camera metric, we average the DA3 and ViPE scores within each clip, then average over clips. Each dataset-level appearance score is the mean of its clip-level scores.

\paragraph{Short-clip protocol.}
\label{app:short-control}
\label{sec:short-control}
The standard protocol evaluates 81-frame clips; the short-clip protocol evaluates their first 16 consecutive frames. CamI2V directly generates these 16 frames, while methods producing 81 frames use the prefix of the same generated video. We rerun both DA3 and ViPE on the 16-frame inputs, independently align the resulting trajectories to the corresponding target prefix, and recompute the metrics above with $T=16$. Baseline configurations are detailed in Appendix~\ref{app:baseline-adaptations}.

\subsection{Baseline Configurations}
\label{app:baseline-adaptations}

For all camera-control baselines, we use the codebases and checkpoints released by their authors. Intrinsics are adjusted for input resizing, and outputs are evaluated at a common resolution.

\paragraph{Depth and trajectory scale alignment.}
Gen3C~\citep{gen3c}, Uni3C~\citep{uni3c}, and Lyra-2~\citep{lyra2} reconstruct scene geometry at inference. Following Gen3C, we align input translations with the reconstruction scale using conditioning-image depth. For Gen3C and Lyra-2, translations are multiplied by the ratio of median MoGe~\citep{moge} depth to median metric Depth Anything V2~\citep{depth_anything_v2} depth. Uni3C uses metric depth from Depth Pro~\citep{depth_pro}. This input alignment uses no ground-truth depth and is separate from the evaluation alignment in Appendix~\ref{app:evaluation-protocol}.

\subsection{Pose Representation and Codec Design Ablations}
\label{app:ablation-protocol}

\paragraph{Compared configurations.}
Table~\ref{tab:ablation} compares raw numerical pose tokens, the three-channel Raxel ray-field representation~\citep{rays_as_pixels}, and ViSPaC within the same joint modeling framework. Two ViSPaC variants isolate choices of identity budget and spatial configuration.

\paragraph{Raw pose tokens.}
For each canonical pose $G_t=(R_t,\mathbf p_t)$, we form a 13-dimensional vector containing the first two columns of $R_t$, the translation $\mathbf p_t$ in the input trajectory's units, and intrinsics $(f_x/W,f_y/H,c_x/W,c_y/H)$, where $W,H$ are the image dimensions. The parameter sequence bypasses the VAE. Following its temporal grouping, the first frame forms one group and subsequent frames are grouped in fours, yielding 21 pose tokens for an 81-frame clip. A two-layer MLP embeds each group, with learned temporal embeddings in place of spatial rotary embeddings. These tokens participate in joint attention with video tokens. A two-layer MLP reads out per-frame parameters; Gram--Schmidt orthogonalization recovers the rotation, while translation is read out directly in the input units.

\paragraph{Raxel.}
At pixel $\mathbf x=(x,y,1)^\top$, let $\mathbf m_t(\mathbf x)=K_t^{-1}\mathbf x/\|K_t^{-1}\mathbf x\|_2$ be the unit camera ray. Following Rays as Pixels~\citep{rays_as_pixels}, we encode $\mathbf r_t(\mathbf x)=R_t\mathbf m_t(\mathbf x)+\mathbf p_t$ in three channels. For our metric-scale data, a single dataset-wide normalization factor maps raxel values to $[-1,1]$, preserving relative scales across clips. Within our shared framework, the floating-point sequences use the same resolution, frozen Wan VAE, and latent patch embedding as ViSPaC. For pose readout, we VAE-decode the predicted latents and undo the global normalization. Following the reference-frame Procrustes formulation, we recover each relative pose by fitting the predicted first-frame raxel map to the current predicted map through centering and SVD.

\paragraph{Codec variants.}
The larger-grid variant uses $\mathbf n=(12,9,13)$, giving 1,404 identities, while retaining the full spatial adaptation procedure. The fixed-configuration variant retains ViSPaC's grid-selection policy but uses the standard layout with one global scale. We select this scale from $\mathcal S$ using only the training subset, maximizing the mean per-clip minimum coverage defined in Appendix~\ref{app:spatial-coverage}; ties favor the smaller scale. Both variants retain the color-coding range, deterministic perturbation rule, disk-size policy, rasterizer, and geometric decoder. Each model is trained and evaluated with its corresponding representation.

\paragraph{Training protocol.}
All configurations are trained for 10K steps on the same 10K-clip subset of the approximately 121K-clip training mixture and evaluated on DL3DV. They share the joint architecture, initialization, data order, optimization and inference settings, and equal P2V/V2P task sampling.

\paragraph{Generation and pose readout.}
Generation follows the camera-control evaluation protocol in Appendix~\ref{app:evaluation-protocol}. Video-conditioned pose readout is evaluated directly from the predicted pose signals. Following the joint relative-pose AUC evaluation used by VGGT~\citep{wang2025vggt}, we evaluate all unordered frame pairs within each clip. For pair $(i,j)$, let $e^R_{ij}$ and $e^t_{ij}$ denote the relative-rotation and translation-direction angular errors, respectively. The translation-direction error accounts for the $180^\circ$ sign ambiguity. We use the joint error $e_{ij}=\max\{e^R_{ij},e^t_{ij}\}$ and report AUC at $15^\circ$ and $30^\circ$. Following VGGT, AUC is the mean of the normalized cumulative error histogram with $1^\circ$ bins up to the threshold, multiplied by 100. We compute AUC per clip and average across clips.

\section{Additional Representation Analyses}
\label{app:representation-analyses}

These analyses examine the two design considerations underlying ViSPaC: selecting a landmark identity budget compatible with visual compression, and allocating those landmarks to maintain coverage across camera views. Section~\ref{app:codec-constraints} examines identity confusion as the grid grows, while Section~\ref{app:spatial-coverage} illustrates how spatial configuration changes coverage at a fixed identity count.

\subsection{Identity Capacity Under Visual Compression}
\label{app:codec-constraints}

We examine how increasing the landmark identity count affects identity distinguishability before and after visual compression. This analysis informs the choice of identity budget by measuring color-identity confusion among matched landmark detections.

\paragraph{Probe construction.}
We evaluate five grid resolutions, ranging from 60 to 1,404 landmark identities (Table~\ref{tab:identity-capacity}), on 100 clips each from DL3DV~\citep{dl3dv}, ScanNet++~\citep{scannetpp}, and TartanAir v2~\citep{tartanair}. For each grid, we select the scale and layout using Appendix~\ref{app:configuration-selection} and render the visual-pose sequence using Appendix~\ref{app:codec-rendering}. We compare the rendered sequence directly (Clean) with its reconstruction through the frozen Wan VAE (VAE).

\paragraph{Measurements.}
We extract landmarks using Appendix~\ref{app:geometric-decoding}, with the known rendering configuration supplied for this probe. Detections are landmark candidates retained by the component and color filters. We assess their identities against the reference landmark projections: a detection is correct if its decoded identity corresponds to a reference landmark and its center lies within the larger of that landmark's projected radius and 1.5 pixels of the reference center. Otherwise, a detection near a reference projection is an identity mismatch; one remote from the reference projections is spurious. The framewise identity mismatch rate is the number of mismatches divided by the total number of correct detections and mismatches, excluding spurious detections.

We average per-clip temporal medians of the defined mismatch rates across clips. Table~\ref{tab:identity-capacity} reports the results plotted in Figure~\ref{fig:identity-capacity}(b).

\begin{table}[!t]
  \caption{Landmark identity mismatch across grid resolutions, before and after frozen Wan VAE compression~\citep{wan2025}.}
  \label{tab:identity-capacity}
  \centering
  \small
  \begin{tabular}{lrrr}
    \toprule
    Grid & Points & \multicolumn{2}{c}{Identity mismatch (\%)} \\
    & & Clean & VAE \\
    \midrule
    $4\times3\times5$ & 60 & 0.00 & 0.00 \\
    $6\times5\times7$ & 210 & 0.00 & 0.19 \\
    $8\times6\times9$ & 432 & 0.17 & 2.98 \\
    $10\times8\times11$ & 880 & 0.55 & 9.73 \\
    $12\times9\times13$ & 1404 & 1.00 & 18.53 \\
    \bottomrule
  \end{tabular}
\end{table}

\paragraph{Results.}
After VAE reconstruction, increasing the grid from 432 to 1,404 identities raises the mismatch rate from 2.98\% to 18.53\%. Clean mismatch rates remain at or below 1.00\% throughout the sweep. These results support limiting the identity budget under visual compression; ViSPaC uses the 210- and 432-identity grids in the lower-mismatch range.

\begin{table}[!t]
  \caption{Additional camera-control results on DL3DV~\citep{dl3dv}. Appearance metrics compare generated and target RGB; camera metrics are reported separately for DA3~\citep{lin2025depth} and ViPE~\citep{huang2025vipe}. PSNR is in dB, ATE and RPE-t in meters, and RPE-r in degrees. Best results are bold and second-best underlined within each column; -- denotes an unevaluated setting.}
  \label{tab:estimator-dl3dv}
  \centering
  \small
  \setlength{\tabcolsep}{5pt}
  \begin{tabular*}{\textwidth}{@{\extracolsep{\fill}}lcccccc@{}}
    \toprule
    & \multicolumn{3}{c}{Standard clip (81 frames)} & \multicolumn{3}{c}{Short clip (16 frames)} \\
    \cmidrule(lr){2-4}\cmidrule(lr){5-7}
    \multicolumn{7}{c}{Appearance} \\
    Method & PSNR$\uparrow$ & SSIM$\uparrow$ & LPIPS$\downarrow$ & PSNR$\uparrow$ & SSIM$\uparrow$ & LPIPS$\downarrow$ \\
    \midrule
    Gen3C & 14.41 & 0.3953 & 0.3879 & 18.35 & 0.5637 & 0.2114 \\
    Uni3C & 13.82 & 0.3766 & 0.4000 & 17.30 & 0.5126 & 0.2269 \\
    Lyra-2 & \underline{14.67} & \underline{0.4069} & \underline{0.3474} & \underline{18.88} & \underline{0.5873} & \underline{0.1656} \\
    RealCam-I2V & 12.75 & 0.3170 & 0.4343 & 16.14 & 0.4525 & 0.2415 \\
    CamI2V & -- & -- & -- & 16.23 & 0.4570 & 0.3228 \\
    Geometry Forcing & 11.28 & 0.2865 & 0.5916 & 14.28 & 0.3907 & 0.4219 \\
    SCoPE & 11.62 & 0.2763 & 0.5309 & 14.22 & 0.3604 & 0.3451 \\
    \ours{} & \textbf{15.90} & \textbf{0.4582} & \textbf{0.3096} & \textbf{20.43} & \textbf{0.6488} & \textbf{0.1473} \\
    \midrule
    \multicolumn{7}{c}{Camera control: DA3} \\
    Method & ATE$\downarrow$ & RPE-t$\downarrow$ & RPE-r$\downarrow$ & ATE$\downarrow$ & RPE-t$\downarrow$ & RPE-r$\downarrow$ \\
    \midrule
    Gen3C & 0.02242 & 0.01355 & 0.19390 & 0.01139 & 0.01405 & 0.19978 \\
    Uni3C & 0.03128 & 0.00991 & 0.16444 & 0.01029 & 0.00901 & 0.16704 \\
    Lyra-2 & \underline{0.01055} & \underline{0.00605} & \underline{0.07134} & \underline{0.00531} & \underline{0.00628} & \underline{0.07567} \\
    RealCam-I2V & 0.08612 & 0.01726 & 0.20918 & 0.01700 & 0.01497 & 0.19661 \\
    CamI2V & -- & -- & -- & 0.00872 & 0.00778 & 0.15591 \\
    Geometry Forcing & 0.03745 & 0.00892 & 0.12907 & 0.00864 & 0.00820 & 0.13962 \\
    SCoPE & 0.09780 & 0.01639 & 0.31334 & 0.01525 & 0.01173 & 0.30432 \\
    \ours{} & \textbf{0.00987} & \textbf{0.00431} & \textbf{0.05336} & \textbf{0.00411} & \textbf{0.00447} & \textbf{0.05987} \\
    \midrule
    \multicolumn{7}{c}{Camera control: ViPE} \\
    Method & ATE$\downarrow$ & RPE-t$\downarrow$ & RPE-r$\downarrow$ & ATE$\downarrow$ & RPE-t$\downarrow$ & RPE-r$\downarrow$ \\
    \midrule
    Gen3C & 0.02187 & 0.01341 & 0.19286 & 0.01089 & 0.01387 & 0.19729 \\
    Uni3C & 0.03217 & 0.01096 & 0.16498 & 0.01026 & 0.00886 & 0.16222 \\
    Lyra-2 & \underline{0.00916} & \underline{0.00518} & \underline{0.06044} & \underline{0.00386} & \underline{0.00487} & \underline{0.05979} \\
    RealCam-I2V & 0.08760 & 0.01658 & 0.20567 & 0.01673 & 0.01470 & 0.18679 \\
    CamI2V & -- & -- & -- & 0.00949 & 0.00807 & 0.16215 \\
    Geometry Forcing & 0.03495 & 0.00783 & 0.11147 & 0.00722 & 0.00712 & 0.10861 \\
    SCoPE & 0.10089 & 0.01647 & 0.31194 & 0.01479 & 0.01179 & 0.30446 \\
    \ours{} & \textbf{0.00866} & \textbf{0.00291} & \textbf{0.03244} & \textbf{0.00268} & \textbf{0.00269} & \textbf{0.03519} \\
    \bottomrule
  \end{tabular*}
\end{table}

\subsection{Projected Coverage Across Spatial Configurations}
\label{app:spatial-coverage}

We examine how spatial allocation changes the number of landmarks available in camera views when the identity count is fixed. The example illustrates the role of scale and layout in maintaining projected coverage along a trajectory.

\paragraph{Coverage measurement.}
For each 81-frame trajectory, we count unperturbed landmark centers that project inside the image with camera depth greater than $0.25$, then compute the minimum count over the clip. These counts measure geometric coverage before rasterization, occlusion, and visual compression. The analysis uses all frames and their individual intrinsics.

\paragraph{Configurations in Figure~\ref{fig:spatial-coverage-analysis}.}
Figure~\ref{fig:spatial-coverage-analysis}(b) shows the forward-moving MatrixCity~\citep{matrixcity} example, comparing the standard layout at $s=16$ with the $+z$-extended layout at $s=8$, both with 432 identities.

\begin{table}[!t]
  \caption{Additional camera-control results on TNT~\citep{tanks_temples}. Appearance metrics compare generated and target RGB; camera metrics are reported separately for DA3~\citep{lin2025depth} and ViPE~\citep{huang2025vipe}. PSNR is in dB, ATE and RPE-t in meters, and RPE-r in degrees. Best results are bold and second-best underlined within each column; -- denotes an unevaluated setting.}
  \label{tab:estimator-tnt}
  \centering
  \small
  \setlength{\tabcolsep}{5pt}
  \begin{tabular*}{\textwidth}{@{\extracolsep{\fill}}lcccccc@{}}
    \toprule
    & \multicolumn{3}{c}{Standard clip (81 frames)} & \multicolumn{3}{c}{Short clip (16 frames)} \\
    \cmidrule(lr){2-4}\cmidrule(lr){5-7}
    \multicolumn{7}{c}{Appearance} \\
    Method & PSNR$\uparrow$ & SSIM$\uparrow$ & LPIPS$\downarrow$ & PSNR$\uparrow$ & SSIM$\uparrow$ & LPIPS$\downarrow$ \\
    \midrule
    Gen3C & 14.58 & 0.4143 & 0.4273 & 18.94 & 0.5674 & 0.2536 \\
    Uni3C & 12.65 & 0.3570 & 0.5014 & 16.07 & 0.4666 & 0.3270 \\
    Lyra-2 & \underline{15.45} & \underline{0.4453} & \underline{0.3514} & \underline{19.92} & \underline{0.6079} & \underline{0.1840} \\
    RealCam-I2V & 13.20 & 0.3538 & 0.4466 & 17.20 & 0.4906 & 0.2463 \\
    CamI2V & -- & -- & -- & 15.33 & 0.4381 & 0.3962 \\
    Geometry Forcing & 10.80 & 0.2800 & 0.6625 & 13.78 & 0.3565 & 0.5046 \\
    SCoPE & 11.74 & 0.3058 & 0.5450 & 14.72 & 0.3923 & 0.3596 \\
    \ours{} & \textbf{15.76} & \textbf{0.4540} & \textbf{0.3368} & \textbf{20.47} & \textbf{0.6283} & \textbf{0.1514} \\
    \midrule
    \multicolumn{7}{c}{Camera control: DA3} \\
    Method & ATE$\downarrow$ & RPE-t$\downarrow$ & RPE-r$\downarrow$ & ATE$\downarrow$ & RPE-t$\downarrow$ & RPE-r$\downarrow$ \\
    \midrule
    Gen3C & 0.10659 & 0.03171 & 0.19393 & 0.01864 & 0.02261 & 0.16439 \\
    Uni3C & 0.14491 & 0.04422 & 0.29040 & 0.01578 & 0.01541 & 0.18182 \\
    Lyra-2 & \underline{0.04762} & \underline{0.01706} & \underline{0.11537} & \underline{0.01185} & \textbf{0.01290} & \underline{0.09414} \\
    RealCam-I2V & 0.15175 & 0.04461 & 0.17789 & 0.03409 & 0.03371 & 0.15891 \\
    CamI2V & -- & -- & -- & 0.02467 & 0.01995 & 0.46767 \\
    Geometry Forcing & 0.16412 & 0.03540 & 0.19024 & 0.02017 & 0.02391 & 0.18580 \\
    SCoPE & 0.19114 & 0.06934 & 0.32511 & 0.03045 & 0.03126 & 0.34353 \\
    \ours{} & \textbf{0.03730} & \textbf{0.01660} & \textbf{0.06926} & \textbf{0.01161} & \underline{0.01333} & \textbf{0.06626} \\
    \midrule
    \multicolumn{7}{c}{Camera control: ViPE} \\
    Method & ATE$\downarrow$ & RPE-t$\downarrow$ & RPE-r$\downarrow$ & ATE$\downarrow$ & RPE-t$\downarrow$ & RPE-r$\downarrow$ \\
    \midrule
    Gen3C & 0.09786 & 0.02737 & 0.20741 & 0.01748 & 0.02422 & 0.21946 \\
    Uni3C & 0.09856 & 0.02873 & 0.30709 & 0.01841 & 0.01735 & 0.20770 \\
    Lyra-2 & \underline{0.04820} & \underline{0.01632} & \underline{0.11329} & \underline{0.01075} & \underline{0.01353} & \underline{0.09038} \\
    RealCam-I2V & 0.15802 & 0.03283 & 0.17129 & 0.02526 & 0.02934 & 0.18244 \\
    CamI2V & -- & -- & -- & 0.02265 & 0.02062 & 0.31018 \\
    Geometry Forcing & 0.19242 & 0.04241 & 0.34314 & 0.01652 & 0.02306 & 0.24046 \\
    SCoPE & 0.18181 & 0.04140 & 0.39256 & 0.03063 & 0.02788 & 0.45895 \\
    \ours{} & \textbf{0.03576} & \textbf{0.01220} & \textbf{0.09414} & \textbf{0.00902} & \textbf{0.01037} & \textbf{0.08315} \\
    \bottomrule
  \end{tabular*}
\end{table}

\begin{figure}[!t]
  \centering
  \includegraphics[width=\textwidth]{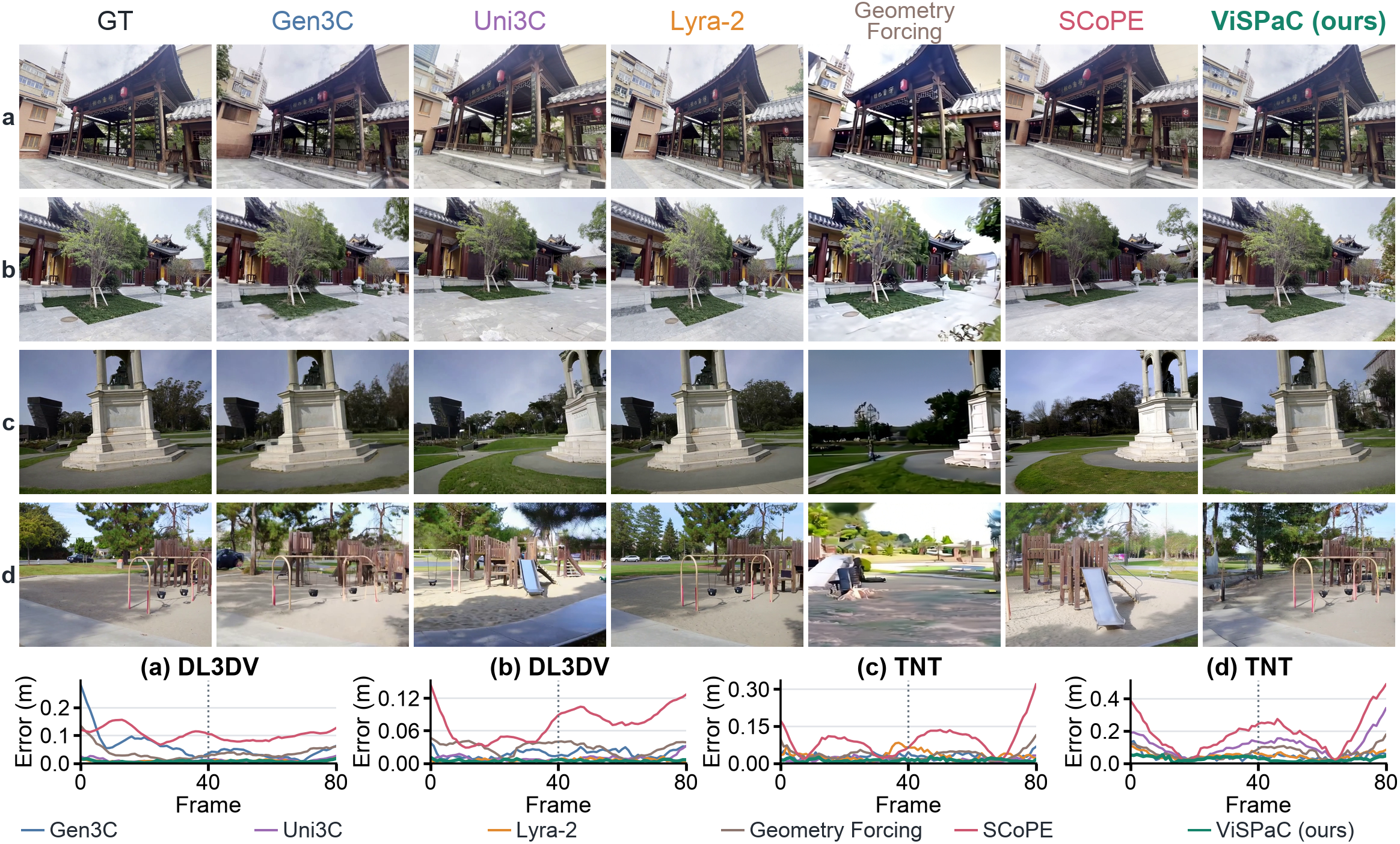}
  \caption{Additional camera-control comparisons with the methods in Figure~\ref{fig:camera-control-comparison}. Rows (a)--(d) show generated views at frame 40 for two DL3DV~\citep{dl3dv} and two TNT~\citep{tanks_temples} clips. The plots show full-sequence camera-position errors from DA3~\citep{lin2025depth} trajectories estimated from generated RGB, using the same method colors; dotted lines mark the displayed frame.}
  \label{fig:appendix-camera-control-extended}
\end{figure}

\section{Additional Quantitative Results}
\label{app:estimator-results}

\subsection{Camera Control}
\label{app:additional-camera-control}

Tables~\ref{tab:estimator-dl3dv} and~\ref{tab:estimator-tnt} expand the main camera-control comparisons with PSNR, SSIM, and LPIPS, together with camera errors from DA3~\citep{lin2025depth} and ViPE~\citep{huang2025vipe}. Each table places standard and short clips side by side, following the evaluation protocol in Appendix~\ref{app:evaluation-protocol}.

ViSPaC leads all appearance metrics across both datasets and clip protocols. It also leads the camera metrics in both estimator groups, except for DA3 translation RPE on short TNT clips, where Lyra-2 scores lower. The average reductions reported in the abstract use the standard-clip scores aggregated over DA3 and ViPE: we compute each dataset's relative reduction against Lyra-2, then average the two percentages with equal weight, yielding 24.7\% for RPE-t and 31.7\% for RPE-r.

\subsection{Video-conditioned Pose Recovery}
\label{app:pose-recovery-results}

As a supplementary assessment, Table~\ref{tab:pose-recovery} evaluates video-conditioned pose recovery on DL3DV~\citep{dl3dv} and TNT~\citep{tanks_temples}, using the same 30K-step joint model as the camera-control comparisons. We compare ViSPaC with DUSt3R~\citep{wang2024dust3r}, VGGT~\citep{wang2025vggt}, and DA3~\citep{lin2025depth}. We use the joint relative-pose AUC defined in Appendix~\ref{app:ablation-protocol}, evaluating all unordered pairs among the final 80 frames of each clip and averaging over clips. All methods retain the same frame-pair denominator. TNT scores measure agreement with the ViPE-derived reference trajectories.

\begin{table}[t]
  \centering
  \caption{Video-conditioned pose recovery on DL3DV and TNT. Joint relative-pose AUC is reported in percent; higher is better. Best results are bold and second-best underlined within each column.}
  \label{tab:pose-recovery}
  \small
  \setlength{\tabcolsep}{8pt}
  \begin{tabular}{lcccc}
    \toprule
    & \multicolumn{2}{c}{DL3DV} & \multicolumn{2}{c}{TNT} \\
    \cmidrule(lr){2-3}\cmidrule(lr){4-5}
    Method & AUC@$15^\circ$ $\uparrow$ & AUC@$30^\circ$ $\uparrow$ & AUC@$15^\circ$ $\uparrow$ & AUC@$30^\circ$ $\uparrow$ \\
    \midrule
    DUSt3R & 23.80 & 40.49 & 26.41 & 45.10 \\
    VGGT & \underline{89.32} & \underline{94.44} & \underline{68.67} & \underline{80.70} \\
    DA3 & \textbf{96.54} & \textbf{98.22} & \textbf{80.63} & \textbf{89.21} \\
    ViSPaC (ours) & 87.23 & 92.52 & 65.16 & 76.56 \\
    \bottomrule
  \end{tabular}
\end{table}

\begin{figure}[!t]
  \centering
  \includegraphics[width=\textwidth]{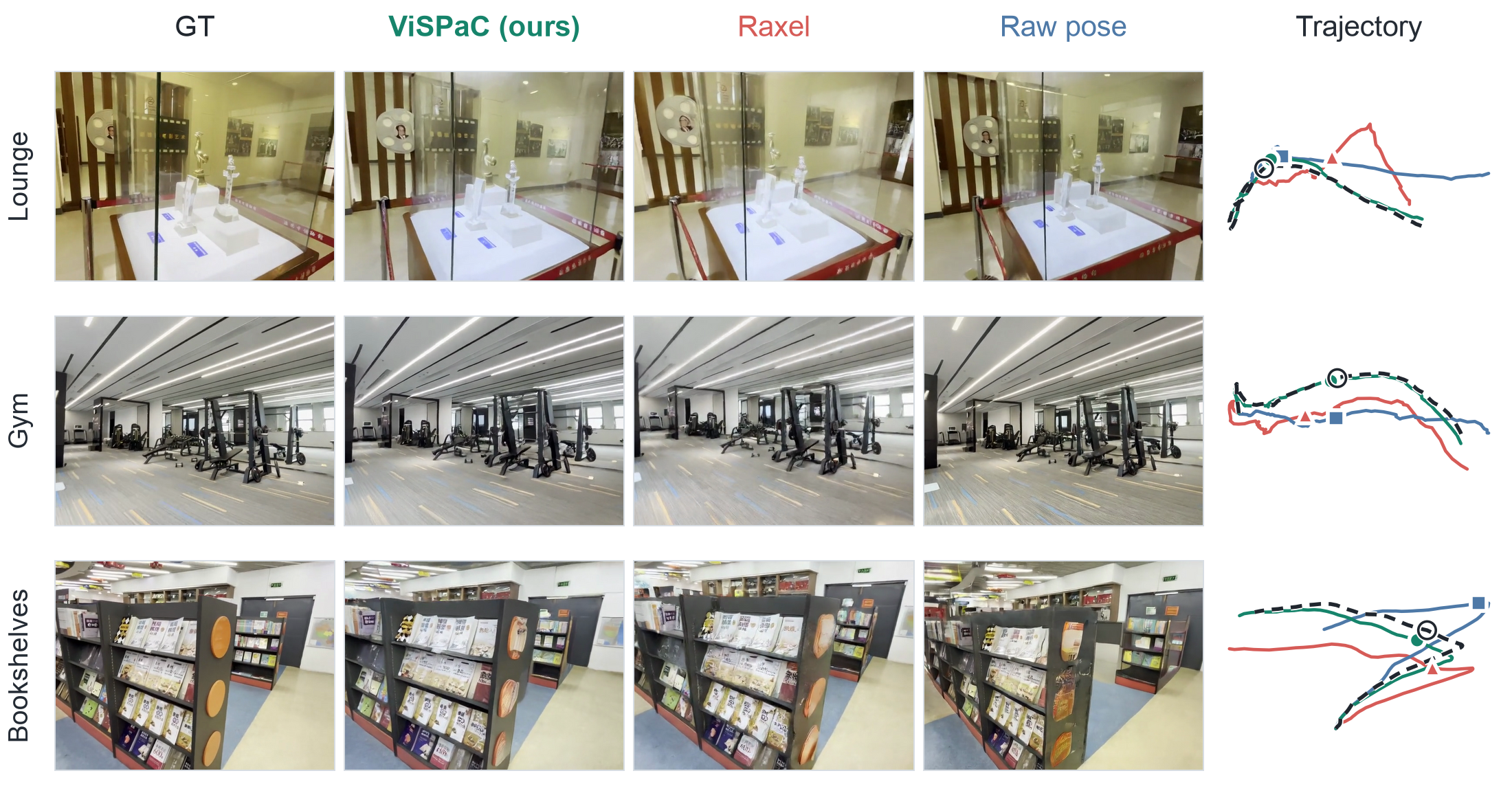}
  \caption{Additional representation ablations on Lounge, Gym, and Bookshelves (top to bottom), comparing ViSPaC with Raxel~\citep{rays_as_pixels} and raw pose. DA3~\citep{lin2025depth} camera paths estimated from generated RGB share a projection, scale, and starting origin per scene. Dashed black denotes GT. Markers locate the displayed frame at $t=48$: an open circle for GT, a filled circle for ViSPaC, a triangle for Raxel, and a square for raw pose.}
  \label{fig:appendix-ablation-extended}
\end{figure}

\section{Additional Qualitative Comparisons}
\label{app:qualitative-results}

Figures~\ref{fig:appendix-camera-control-extended} and~\ref{fig:appendix-ablation-extended} extend the camera-control and representation comparisons in Figures~\ref{fig:camera-control-comparison} and~\ref{fig:ablation-p2v}, respectively, to additional scenes.

\subsection{Extended Camera-Control Comparisons}
\label{app:extended-camera-control}

In Figure~\ref{fig:appendix-camera-control-extended}(c), several baselines shift the monument toward the image boundary, changing how much of it is visible. In row (d), the methods differ in the placement of the playground equipment relative to the foreground tree. ViSPaC more closely matches the target framing in these examples, while its position errors remain low across the displayed DL3DV and TNT sequences. For the trajectory displays in Figure~\ref{fig:camera-control-comparison}, we subtract each path's first camera center to give all paths a common starting origin. Position-error curves retain the evaluation alignment described in Appendix~\ref{app:evaluation-protocol}.

\subsection{Extended Representation Ablations}
\label{app:extended-ablation}

In Figure~\ref{fig:appendix-ablation-extended}, the Gym example shows differences in the arrangement of exercise machines and columns; in Bookshelves, they appear in the orientation of the foreground shelf and the extent of its visible side panel. ViSPaC more closely matches these target views, and its estimated camera paths track GT more closely than those of Raxel and raw pose.

\section{Limitations}
\label{app:limitations}

Our spatial codebook is designed around priors observed in the training data. Although the diverse training scenes support a broad range of camera trajectories, trajectories with spatial extents or viewing patterns substantially different from these priors may require adapting the codebook. Geometric recovery also assumes known camera intrinsics; extending it to uncalibrated videos would require accounting for unknown intrinsics.

\end{document}